%% file: main.tex
\documentclass[]{unireason}

\usepackage{tabularx}
\usepackage{array}
\usepackage{makecell}

\usepackage{ragged2e}

\usepackage{fontawesome}

\usepackage{xurl}

\usepackage{xspace}
\newcommand{\modelname}{\textbf{GWM-Elysium-v1}\xspace}

\newcommand{\tablestyle}[2]{\setlength{\tabcolsep}{#1}\renewcommand{\arraystretch}{#2}\centering\small}

\usepackage{parskip}

\title{%
  \begin{minipage}[t]{0.90\textwidth}
    \centering
    \fontsize{14.5pt}{17pt}\selectfont\bfseries
    \modelname{}: Towards Agent-Driven World Models\\
    for Real-Time Omni Streaming Interaction\par
  \end{minipage}%
}

\author{%
  \fontsize{10pt}{12pt}\selectfont\bfseries
  SII-OpenGWM Elysium Team%
}

\titlefigure{%
  \begin{minipage}{\linewidth}
    \centering
    \captionsetup{type=figure,skip=5pt}
    \includegraphics[width=0.92\linewidth]{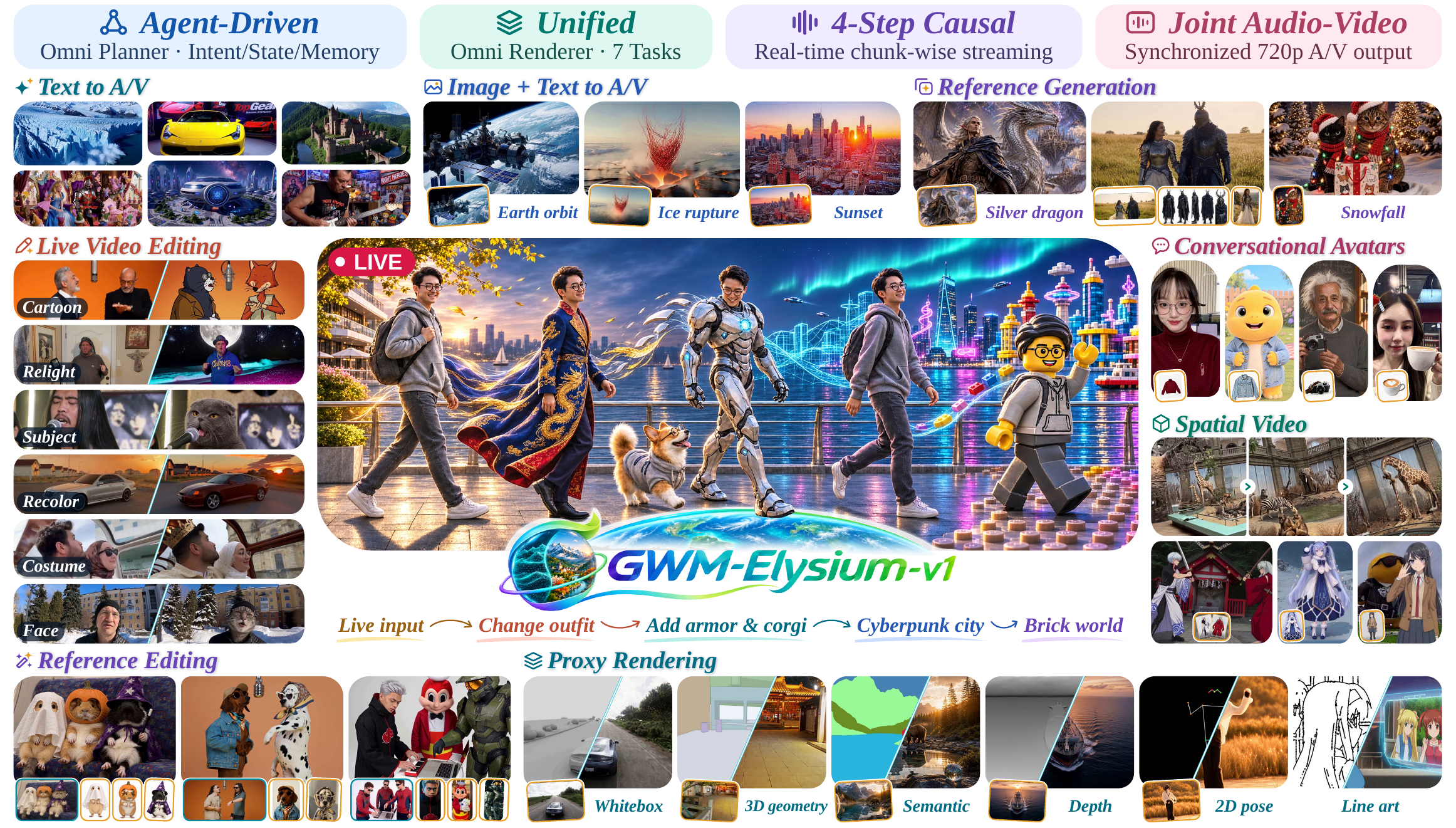}
    \caption{\textbf{Overview of \modelname{}.}
An agent-driven omni streaming world model that unifies seven interactive media tasks through unified Omni Planner–Renderer architecture, transforming multimodal inputs into continuous 720p video with synchronized audio in real time.}
    \label{fig:teaser}
  \end{minipage}%
}

\input{sections/0_abstr}

\begin{document}
\maketitle

\widowpenalty=10000
\clubpenalty=10000

\input{sections/1_intro}
\input{sections/3_method}
\input{sections/4_exp}
\input{sections/2_related}
\input{sections/5_conclu}

\setlength{\bibsep}{8.5pt plus 0.5pt minus 0.5pt}
\renewcommand{\bibfont}{\small\interlinepenalty=10000}
\bibliographystyle{unsrtnat}
\bibliography{unireason}

\clearpage

\beginappendix
\input{sections/6_appendix}

\end{document}

%% file: sections/0_abstr.tex
\abstract{
Real-time interactive world modeling requires reasoning about how the world evolves and rendering these changes with rich audiovisual detail while maintaining consistency across interactions.
Bridging this gap between intelligent planning and continuous generation remains a central challenge, as conventional generative models are primarily designed for offline synthesis.
To address this challenge, we present \modelname{}, an Agent-Driven Real-Time Omni Streaming Interactive World Model that unifies agent-based planning with real-time audiovisual generation.
At its core, We co-design the Omni Planner and Omni Streaming Renderer around a \textbf{stateful multimodal reference sequence}, a unified control protocol that connects high-level intentions with fine-grained generation while preserving persistent world state across interactions. 
To make this capability practical for real-time interaction, we transform a bidirectional base model into a few-step, controllable causal omni-streaming renderer shared across seven tasks. 
Furthermore, to ensure coherent and responsive interactions, we introduce \textbf{segment-aligned scoring} with pre-switch frame context, reducing the seam break rate from 17.5\% to 0.6\% across 238 multi-turn sessions, and integrate \textbf{real-time serving and spatial rendering} for geometrically consistent spatial streaming interactions.
\modelname{} outperforms its bidirectional base model across all five benchmarks, surpasses specialist editors and renderers, and achieves the top ranking on RefVIE-Bench, WorldDraft, and the generalization split of SolarRenderer-Bench, ahead of leading commercial models. 
These results demonstrate the potential of agent-driven omni-streaming generation as a unified foundation for interactive world modeling, opening up new possibilities for live creation, conversational avatars, spatial exploration, embodied play, and immersive interactive experiences.\looseness=-1

}

\newcommand{\gwmResource}[3]{%
  \noindent\href{#3}{%
    \makebox[1.15em][c]{#1}\hspace{0.4em}%
    \makebox[7.45em][l]{\textbf{#2:}}%
    {\fontfamily{lmtt}\selectfont #3}%
  }\par
}

\renewcommand{\checkdatalist}{%
  \begingroup
  \hypersetup{urlcolor=[HTML]{10565B}}%
  \fontsize{10}{15}\selectfont

  \gwmResource{\faGithub}{GitHub Repo}
    {https://github.com/OpenGWM/GWM-Elysium}

  \gwmResource{%
    \raisebox{-0.2em}{%
      \includegraphics[height=1.15em]{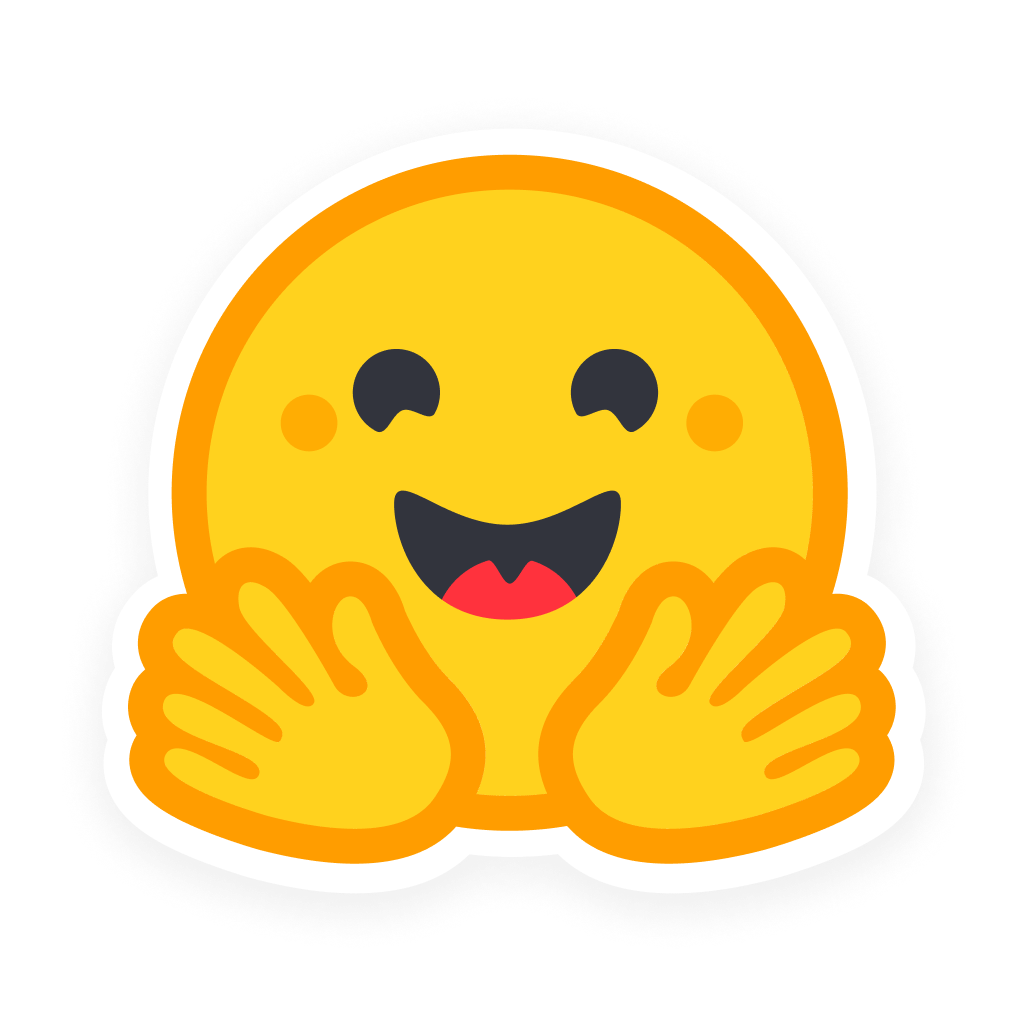}%
    }%
  }{Model}
    {https://huggingface.co/OpenGWM/GWM-Elysium-v1}

  \gwmResource{\faGlobe}{Project Page}
    {https://opengwm.github.io/GWM-Elysium-v1}

  \endgroup
}

%% file: sections/1_intro.tex
\section{Introduction}

A world model predicts how an environment evolves in response to actions~\cite{ha2018world,hafner2023mastering}.
We study interactive world models that render this evolution as a continuous stream of synchronized audio and video.
Within a single session, a user may explore a 3D scene, introduce a character from a reference image, and modify the surroundings while conversing with the character~(Figure~\ref{fig:teaser}).
A single instruction can have lasting effects on a character's appearance or the layout of a scene, even when subsequent requests make no mention of either.
The model must determine which earlier constraints remain active and how to apply a new instruction without disrupting ongoing motion or dialogue.

Bidirectional video diffusion models combine text, images, and video through attention over an entire clip~\cite{H3,mao2026lynnreal,omniweaving2026}.
In a live stream, the model must generate each chunk before future observations become available.
Causal models address this constraint for streaming video editing~\cite{xiao2026joyai}, camera control~\cite{echowm}, and rendering from spatial proxies~\cite{fang2026solarrenderer,wang2026code,streamrenderh3_2026}.
Recent systems also model events in a persistent world~\cite{wanstreamer} or use an agent to modify a running simulation~\cite{zhang2026vidu}.
Unifying these capabilities requires a mechanism that translates partial user requests into a consistent set of controls for a single causal audiovisual renderer.

This setting poses four technical challenges.
\textbf{Coordination} requires the planner and renderer to reconcile turn-level instructions with persistent subject references and frame-by-frame visual inputs.
\textbf{Causality} must be enforced throughout reference encoding and joint audiovisual denoising to prevent leakage from future chunks.
\textbf{Continuity} requires limiting autoregressive drift over long sequences and preserving ongoing motion at instruction boundaries.
\textbf{Latency} constraints differ for video playback and head tracking. The renderer must sustain the playback rate, while the headset must respond to head motion between chunks.

We present \modelname{}, an agent-driven
omni interactive world model for real-time audiovisual streaming.
A \emph{Stateful Multimodal Reference Sequence} serves as both the world state maintained by the \emph{Omni Planner} and the conditioning input to the \emph{Omni Streaming Renderer}.
The sequence links subjects in structured text to reference images and incorporates an optional first frame, live video, and spatial proxies.
Using interaction memory and recent frames, the planner interprets each request, plans dialogue and actions, and revises only the affected entries.
At the next chunk boundary, the renderer combines the updated sequence with recent audiovisual history.
We adapt the 33B MiniMax-H3 diffusion transformer~\cite{H3} for streaming by encoding incoming video one chunk at a time.
Attention is bidirectional within each chunk and causal across a sliding window of recent chunks.
The same backbone generates 720p video and stereo audio across seven tasks, including synchronized speech and motion for conversational avatars.

Our four-stage curriculum begins with multitask training of a bidirectional teacher on data annotated for subject identity and attribute retention.
The causal student learns through chunk-wise teacher forcing, followed by multi-event interleaving.
We then combine Self Gradient Forcing~\cite{zhuang2026self} with distribution matching distillation~\cite{yin2024one} on the student's own rollouts.
A fixed scoring window can span two distinct instructions.
Scoring each segment in isolation, however, discards the visual context at the transition.
We therefore sample one segment per multi-event rollout and score it under its own instruction.
For a segment following an instruction change, the teacher and critic also receive the last frame the student generated before the switch.

In our benchmarks, the renderer uses eight denoising steps for the first chunk and four thereafter.
To sustain real-time playback, we pipeline encoding, denoising, and decoding across GPUs and update conditions in place with a segmented key--value cache.
For spatial interaction, we render the static scene with 3D Gaussian splatting~\cite{kerbl20233d} and composite generated video of dynamic events into the current view.
Two-stage rotational reprojection lets the headset respond to head motion at each display refresh, independently of the video generation rate.

We evaluate \modelname{} on six benchmarks spanning five tasks.
It outperforms its bidirectional base on all five shared benchmarks and ranks first overall on RefVIE-Bench~\cite{eval_kiwi}, WorldDraft~\cite{eval_worlddraft}, and the generalization split of SolarRenderer-Bench~\cite{fang2026solarrenderer}.
We highlight three contributions.
\begin{itemize}
\item \textbf{A stateful planner--renderer interface.}
We represent the planner's evolving world state as a stateful multimodal reference sequence that directly conditions one 33B causal renderer across seven tasks.
The planner can revise individual constraints while retaining earlier subject bindings.
On the Interactive track of StreamAV-Bench~\cite{eval_streamav}, the full system leads both streaming baselines on 8 of 11 metrics.

\item \textbf{Distillation across instruction changes.}
We introduce segment-aligned scoring, aligning each scoring window with a single instruction and condition the teacher and critic on the student's pre-switch frame.
Across 238 multi-turn sessions, this reduces the seam break rate from 17.5\% to 0.6\% and raises the content execution rate from 53\% to 68\% relative to fixed-window scoring.

\item \textbf{Real-time serving and spatial rendering.}
We combine a disaggregated GPU pipeline with a segmented key--value cache for in-place updates.
For spatial interaction, two-stage reprojection updates the hybrid 3DGS--video view between chunks.
On two H200 nodes, our video-only pipeline takes a median of 442.3\,ms per 17-frame chunk, within the 708.3\,ms budget at 24~fps.
\end{itemize}

%% file: sections/3_method.tex
\section{Data Preparation}

\begin{figure}[htbp]
  \centering
  \includegraphics[width=\textwidth]{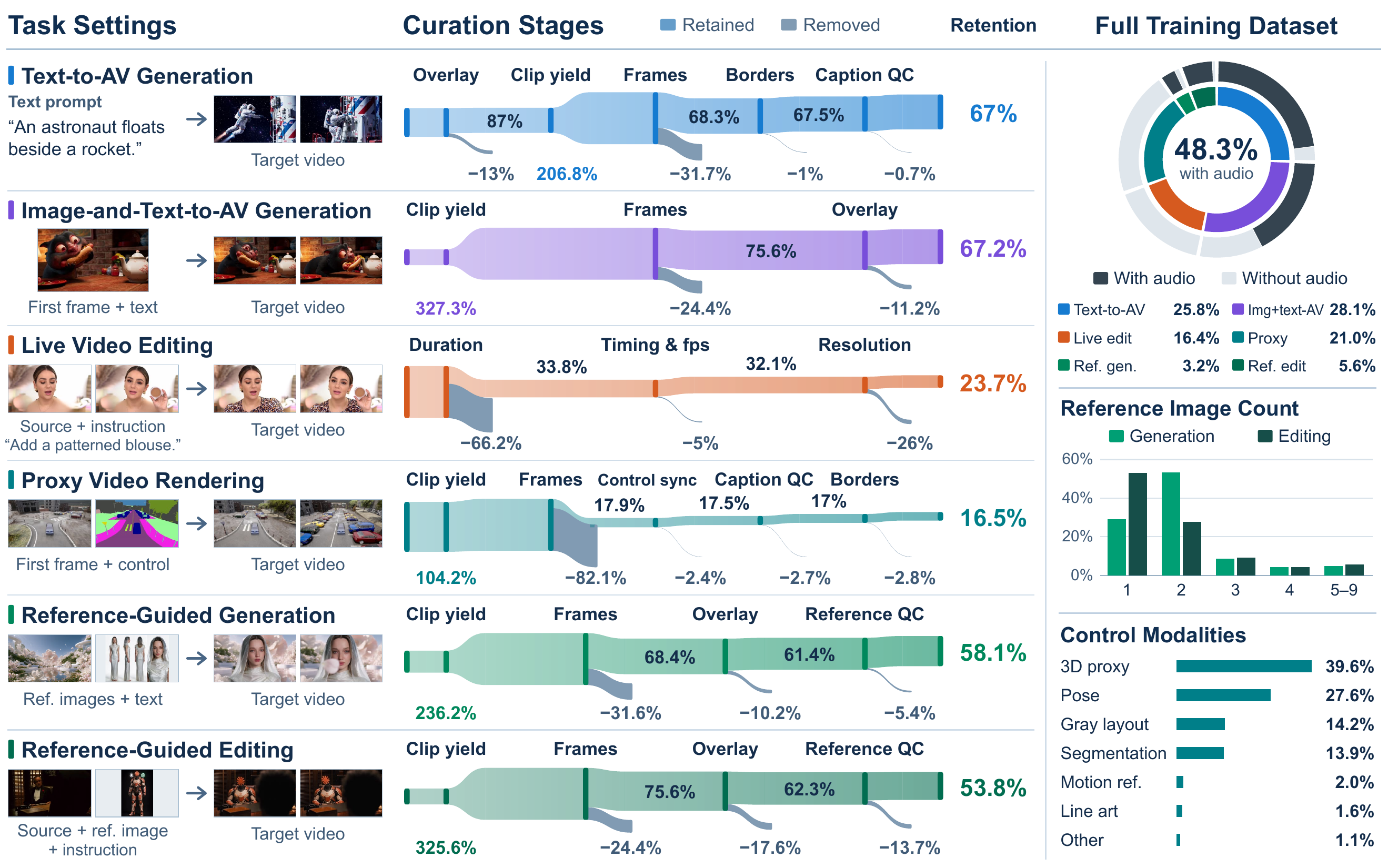}
  \caption{\textbf{Task settings, data curation, and training set composition.}
The left panel shows example inputs and targets for each task. The center panel tracks retention and removal across curation stages. Removal rates are relative to the input at each stage. Clip yield can exceed 100\% when one video produces multiple clips. On the right, the inner ring shows task shares and the outer ring shows audio availability within each task. The bar charts compare the number of reference images in reference-guided generation and editing for samples with one to nine images, and show the distribution of control modalities among proxy video rendering samples.}
  \label{fig:data-distribution}
\end{figure}

We pair each target video with conditioning inputs that the agent can supply at inference time. These inputs may include text, a first frame, reference images, or a source or control video aligned in time with the target. Figure~\ref{fig:data-distribution} illustrates the six task settings and shows how the training data are distributed across them.

Generation accounts for 57.0\% of the records. These tasks condition on text alone, text and a first frame, or text and one or more reference images. The remaining 43.0\% cover live video editing, proxy video rendering, and reference-guided editing. Each of these tasks provides a video that specifies how the scene evolves over time. This split gives comparable coverage to generation from static inputs and generation conditioned on a temporal sequence.

We determine audio availability from the target video, using the edited output for editing tasks. In total, 48.3\% of targets contain an audio track and are candidates for joint audiovisual supervision. Targets without a track contribute only visual supervision. We distinguish a missing track from a valid recording of silence, as described in Section~\ref{sec:data-preprocessing}.

For proxy video rendering, we draw on rendering engines, simulators, and reconstructed scenes with known geometry and camera parameters. We pair each target video with a text description and two complementary visual inputs. The first RGB frame of the target provides a reference for the appearance of the scene and its subjects, while a control video aligned frame by frame with the target captures scene geometry and motion over time. The control video typically takes the form of untextured renders, pose skeletons, grayscale scene layouts, or semantic segmentation maps. Section~\ref{sec:data-pairing} details how we construct these pairs.

\subsection{Preprocessing and Quality Filtering}
\label{sec:data-preprocessing}

\begin{figure*}[t]
  \centering
  \includegraphics[width=\textwidth]{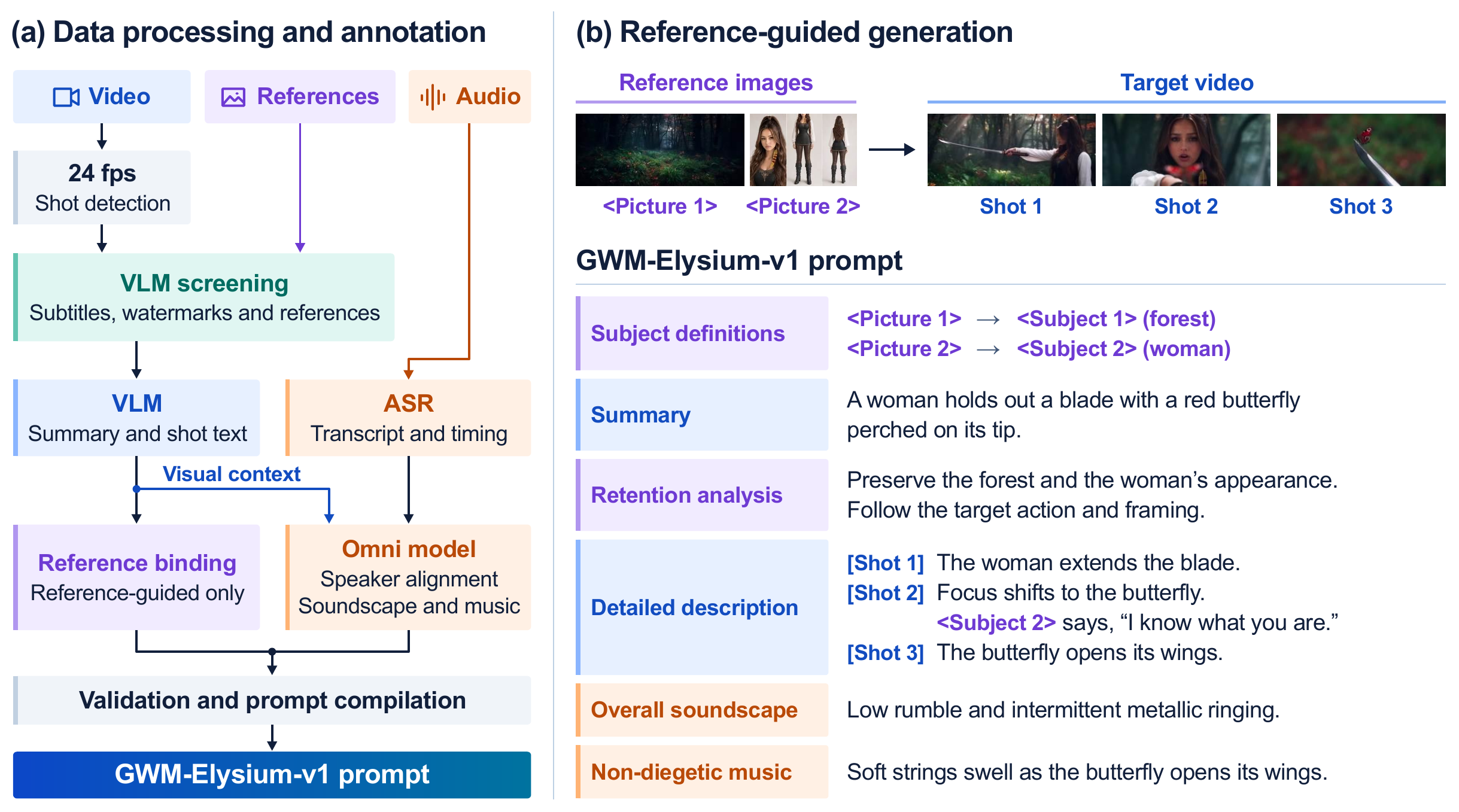}
  \caption{\textbf{Data processing and annotation.}
  (a) We standardize frame rates, detect shot boundaries, and screen videos and reference images. Visual captioning and speech recognition run in parallel. The audio model uses visual context to associate speech with visible speakers and to describe the soundscape and music.
  (b) In this reference-guided generation example, one image supplies the forest setting and the other supplies the character's appearance. The six-part \modelname{} prompt links these references to the action and dialogue across three shots. The music description is illustrative.}
  \label{fig:data-processing-annotation}
\end{figure*}

Figure~\ref{fig:data-processing-annotation} shows how we process source media, screen candidate clips and references, and combine visual and audio annotations into a structured training prompt.

\paragraph{\textbf{Temporal sampling.}}
We target 24 frames per second (fps) and resample or discard videos whose frame rates deviate from this target by more than 0.5 fps. We use OmniShotCut~\cite{wang2026omnishotcut} to detect shot boundaries and combine them with event boundaries to identify intervals that do not span a cut. Within these intervals, the sampler selects windows of \(17n+5\) frames in pixel space, as required by the video codec. Since \(n\) is a positive integer, the shortest valid window contains 22 frames. The full clip can be of any length as long as it accommodates at least one such window.

\paragraph{\textbf{Visual quality and motion.}}
We screen candidate clips for insufficient sharpness, overexposure, underexposure, and compression artifacts~\cite{nan2025openvid}. Across frames, we check for severe camera shake and persistent black borders. To distinguish fixed borders from dark regions within a scene, we examine whether dark bands along the same edge maintain a consistent width over time. For proxy video rendering, we also require frame-by-frame alignment between the control video and the target.

\paragraph{\textbf{Subtitles and watermarks.}}
We use Qwen3.8-27B~\cite{qwen2026qwen3827b} to filter out clips with burned-in subtitles, watermarks, or other overlays while retaining text that belongs to the scene, such as lettering on signs. To catch brief overlays, we sample frames approximately every 0.5 seconds across the video and include both the first and last frames.

\paragraph{\textbf{Audio quality.}}
We distinguish recorded silence from missing audio when assigning supervision. For videos with an audio track, we verify the sample rate, channel layout and reject recordings with clipping. If the track passes these checks, very low amplitude can serve as evidence of silence. Videos without an audio track provide no such evidence, so we use them for visual supervision only.

\paragraph{\textbf{Reference leakage.}}
When a reference image comes from the same scene as the target, the model may copy the background along with the subject~\cite{chen2026phantomdata}. To guard against direct frame copying, we check the temporal distance between reference frames and the target window. Image-and-text-to-AV generation is an exception. To match the input available at inference, the keyframe sampler provides only the window's first frame as a visual reference. For geometric proxies, we remove texture and lighting cues, fill foreground regions that could reveal original RGB pixels, and check whether fine texture can still be reconstructed from the proxy alone.

\subsection{Multimodal Pair Construction and Annotation}
\label{sec:data-pairing}
\label{sec:data-annotation}

As in VACE~\cite{jiang2025vace}, we use a common input format for generation and editing. Each training pair consists of a target window and the inputs available at inference time. Across all six tasks in Figure~\ref{fig:data-distribution}, we describe what happens in the target independently of the supplied references. We then specify how those references constrain the output, as illustrated in Figure~\ref{fig:data-processing-annotation}(a).

\paragraph{\textbf{Target captioning.}}
We pair a video-level summary with a description of each shot, as in Shot2Story~\cite{han2025shot2story}. For long videos, we use Kimi K3~\cite{kimi2026kimik3} to generate both. We sample the 24 fps target at approximately 8 fps, retaining the video endpoints, the first and last frames of each shot, and key frames from transitions. Within each annotation window, the model examines the final frame to establish the subjects' end states and a sparser sequence of frames to characterize camera motion and changes in viewpoint.

Combining these observations with the main frame sequence and the shot list, the model describes events in chronological order, distinguishing within-shot motion from cuts and transitions. If the input exceeds the image count or size limit for a single request, we process overlapping windows and merge their descriptions against the global shot list. We remove duplicate descriptions of the overlap and verify shot numbering, coverage, and temporal boundaries.

\paragraph{\textbf{Audio annotation.}}
For targets with a valid audio track, speech recognition runs in parallel with visual captioning. We use Nemotron 3.5 Transcribe~\cite{nvidia2026nemotron35transcribe} to transcribe speech and estimate when each speaker is active. We combine these intervals with visual evidence to link utterances to visible speakers when the association is clear. When the audio track contains no usable dialogue, Qwen3.8-Omni~\cite{qwen2026qwen38omni} describes ambient sounds, sound effects from on-screen actions, and non-diegetic music.

\paragraph{\textbf{Task-specific conditioning.}}
For \textbf{Text-to-AV generation}, the caption alone specifies the target. For \textbf{Image-and-text-to-AV generation}, we also extract the first RGB frame of the selected window. This ensures that the conditioning image matches the start of the target sequence even when the window begins partway through the original video.

For \textbf{Live video editing}, we pair the edited target with the original source video and an instruction specifying what to change and what to preserve. For \textbf{Proxy video rendering}, the control sequence specifies geometry and motion, while the target window's first RGB frame establishes appearance. Whenever a task supplies a source or control video, we sample both streams within their shared time interval, decoding the same number of frames from the same start time at 24 fps.

For \textbf{Reference-guided generation}, we pair the target with one to nine images depicting subjects, objects, or scene attributes. Multiple images may show different views of the same subject. \textbf{Reference-guided editing} also supplies a source video aligned with the target. The images specify which appearances or attributes to transfer to the edited output.

\paragraph{\textbf{Reference screening and binding.}}
A subject visible in the full video may be absent from the selected window. For both reference-guided tasks, we therefore use a VLM to compare each supplied image with frames from that window before captioning. The model considers category, silhouette, and dominant colors, relying on non-facial cues for people. For long videos, we sample frames at 2 fps and flag uncertain matches for review. On selected short-clip datasets, we remove an image only if enlarged views and a frame-by-frame check both confirm that its subject is absent. We preserve the order of the retained images and record their original indices and the frame indices supporting each match.

Once the target caption is available, we extract candidate phrases from the summary and shot descriptions, recording each phrase's identifier, text span, and grammatical number. The binding model receives the caption, the indexed phrases, the retained images, and, for editing, sampled frames from the source video. It links each subject to the images that depict it and the phrases that mention it. The model specifies whether to preserve a subject's identity, transfer attributes such as style or lighting, or replace an object. For replacements, it must also locate the original object in the source video.

\paragraph{\textbf{Validation and prompt compilation.}}
The compiler verifies that every reference index exists and every retained image has a valid binding. It flags uncertain matches, conflicting assignments to the same span, and links between a single subject and a phrase denoting a group. After inserting subject tags, it checks that removing them restores the original summary and shot descriptions byte for byte.

The compiler derives subject definitions and retention constraints from these bindings. For inputs with fixed roles, such as the first frame or a control video, it generates them directly. It combines these fields with the visual and audio descriptions to produce the six-part prompt shown in Figure~\ref{fig:data-processing-annotation}(b). 

The prompt preserves shot order through \texttt{[Shot k]} markers. We store exact timestamps, frame indices, and offsets between synchronized streams separately on the target timeline. For streaming samples, the boundaries of each window determine which references are available at each point in time.

\subsection{Training Mixture and Stage-Specific Sampling}
\label{sec:data-training-mixture}

As shown in Figure~\ref{fig:data-distribution}, image-and-text-to-AV generation and text-to-AV generation together account for 53.9\% of the video dataset, followed by proxy video rendering at 21.0\%. The distribution of reference inputs varies across tasks. Two reference images are most common in reference-guided generation (53.4\%), whereas reference-guided editing typically uses a single reference image (53.1\%) alongside the source video. Among proxy video rendering samples, 3D proxies and pose skeletons together account for 67.2\%, complemented by grayscale layouts, semantic segmentation maps, and other control modalities.

During training, we sample from a broader mixture of six tasks and further adjust this mixture across training stages. The bidirectional stage uses the full mixture to learn mappings from diverse reference inputs to targets. The causal stage focuses on video tasks whose conditions are available as generation proceeds, including source frames and pose tracks up to the current chunk, as well as proxies produced as the engine state evolves. The long-horizon stage emphasizes examples that expose accumulated drift, particularly those involving sustained camera motion, persistent character identities, or repeated structures.

\section{\modelname}
\begin{figure}[t]
  \centering
  \includegraphics[width=\linewidth]{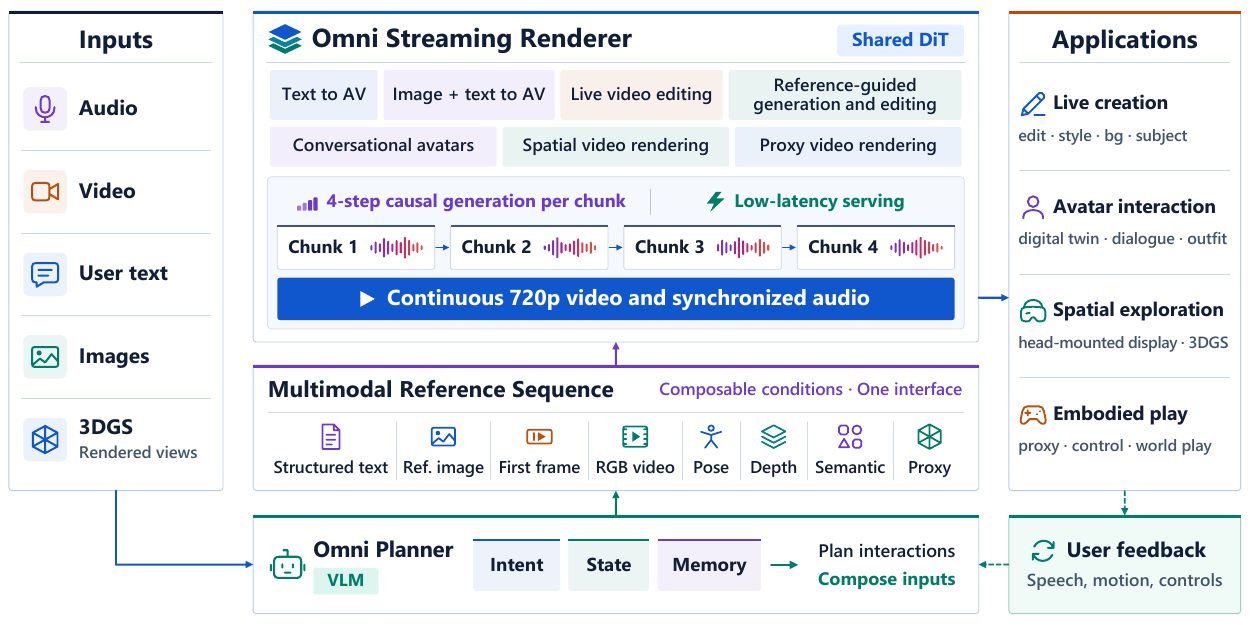}
  \caption{\textbf{Overview of \modelname architecture.} The Omni Planner translates multimodal inputs and user feedback into a Stateful Multimodal Reference Sequence that conditions the Omni Streaming Renderer, a shared causal DiT that generates 720p video with synchronized audio in four denoising steps per chunk.}
  \label{fig:gwm-overview}
\end{figure}

\modelname{} is an agent-driven world model for real-time interactive streaming. It continuously generates synchronized audio and video in response to multimodal user input. Figure~\ref{fig:gwm-overview} illustrates our unified Omni Planner--Renderer architecture.

\begin{figure}[t]
  \centering
  \includegraphics[width=0.95\linewidth]{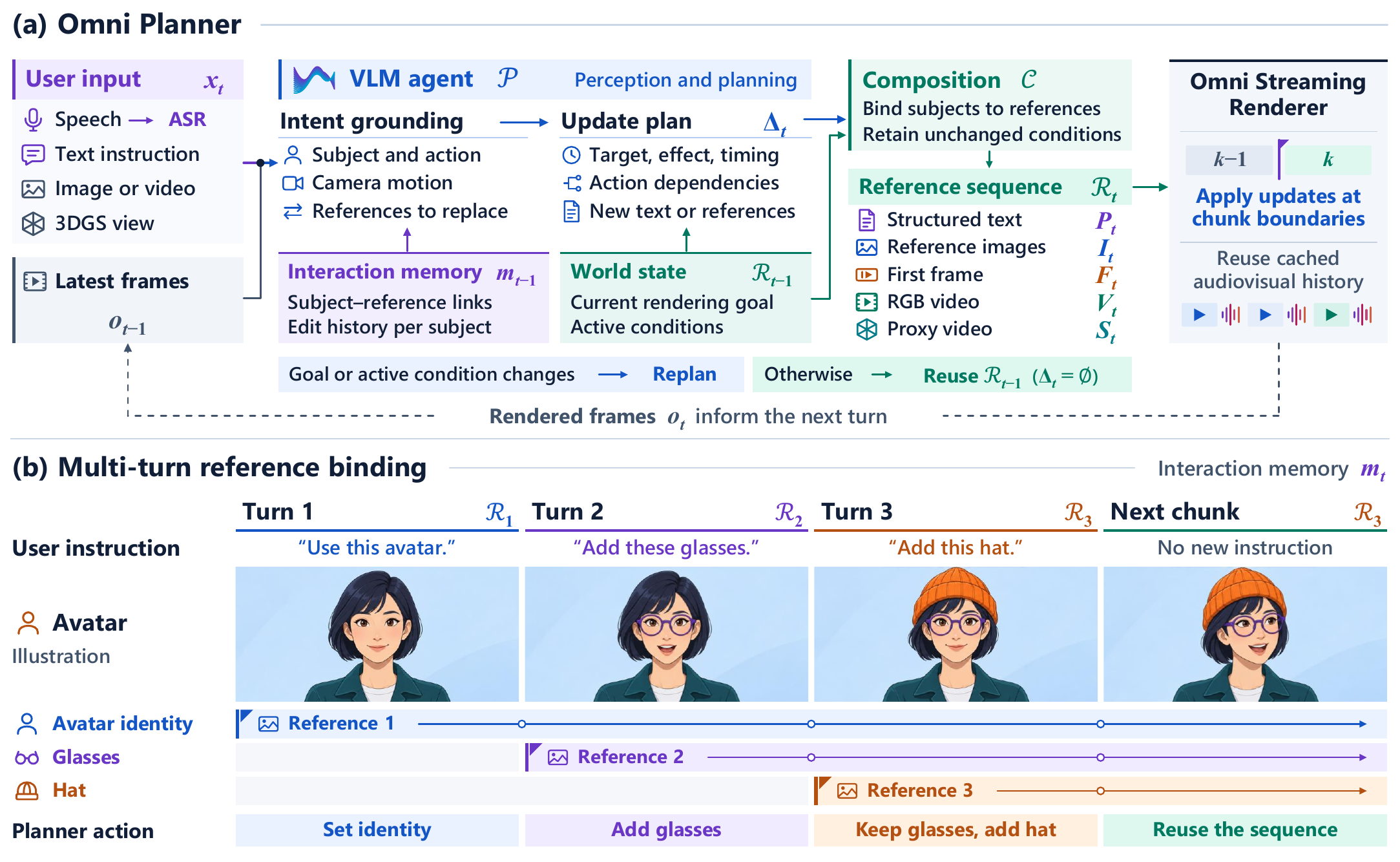}
  \caption{\textbf{The Omni Planner pipeline and multi-turn reference binding.} The planner uses the latest rendered frames and interaction
  memory to update only the conditions in \(\mathcal{R}_{t-1}\)
  affected by the user's request. The renderer switches to
  \(\mathcal{R}_t\) at the next chunk boundary.}
  \label{fig:gwm-planner}
\end{figure}

The Omni Planner is a vision-language model (VLM) agent~\cite{qwen4-35ba3b, google_gemini38_flash_2026} that interprets multimodal user requests, tracks the evolving scene across turns, and plans interactions (Figure~\ref{fig:gwm-planner}). The planner organizes structured text, visual references, and video-based control signals into a Stateful Multimodal Reference Sequence, which serves as the unified multimodal control protocol between the Omni Planner and the Omni Streaming Renderer.

The Omni Streaming Renderer is a 33B audiovisual diffusion transformer (DiT) shared across all seven tasks. It generates the stream causally, one chunk at a time. Given the active references and recent audiovisual history, the renderer jointly denoises the audio and video latents of each chunk in four steps.

Section~\ref{sec:gwm-planner} describes how the Omni Planner interprets user input and determines when to update the world state and rebuild the Stateful Multimodal Reference Sequence, and shows how conditions combine across seven tasks. Section~\ref{sec:gwm-renderer} details the architectural changes and progressive training that transform a pretrained audiovisual foundation model into the causal Omni Streaming Renderer controlled through this sequence. We then present our streaming inference infrastructure.

\vspace{6pt}
\subsection{Omni Planner}
\label{sec:gwm-planner}

\paragraph{\textbf{Multimodal Perception and Intent Understanding.}}
At turn \(t\), the VLM interprets user input \(x_t\) against the latest rendered frames \(o_{t-1}\), identifying the subject and requested action, the intended camera motion, or the reference elements to replace. The input \(x_t\) combines the user's instruction with any accompanying images or videos, and a lightweight automatic speech recognition (ASR) model transcribes spoken instructions. For spatial interaction, \(x_t\) may also include a 3D Gaussian scene rendered from the current camera pose.

\paragraph{\textbf{World State and Interaction Memory.}}
We represent the world state at turn \(t\) by the active reference sequence \(\mathcal{R}_t\), which specifies the current rendering goal and the constraints still in effect. Interaction memory \(m_t\) links subjects in the rendered frames to their visual references and records how successive instructions have modified each subject. The planner updates only the entries affected by the request: if a user first asks an avatar to wear the glasses in a photograph and then adds a hat, the photograph remains the reference for the glasses.

\paragraph{\textbf{Interaction Planning.}}
At turn \(t\), the planner \(\mathcal{P}\) determines how to update the active reference sequence from the user input, latest observation, world state, and interaction memory:
\begin{equation}
  \Delta_t = \mathcal{P}(x_t,o_{t-1},\mathcal{R}_{t-1},m_{t-1}),
  \label{eq:gwm-planner}
\end{equation}
with \(o_0\), \(\mathcal{R}_0\), and \(m_0\) initially empty. The update plan \(\Delta_t\) specifies the target, intended effect, and timing of each operation, together with any new instructions or visual references; when a request contains multiple instructions, the planner decides which actions can run in parallel and which depend on earlier ones. In multi-turn avatar dialogue, \(\Delta_t\) specifies the avatar's reply and accompanying actions in structured text, which the renderer uses to jointly generate speech and motion. In interleaved live video editing, the planner incorporates new edits while preserving earlier ones that still apply, with source frames guiding motion.

\paragraph{\textbf{Stateful Multimodal Reference Sequence.}}
The reference sequence \(\mathcal{R}_t=(P_t,I_t,F_t,V_t,S_t)\) is the control protocol between planner and renderer. Each condition is defined by its role and temporal scope, and the planner includes only those the current task requires. Structured text \(P_t\) specifies the rendering goal. Its full form has six fields: subject definitions linking entities to indexed images and videos, a goal summary, a retention analysis marking attributes to preserve, transfer, or replace, a per-shot description of actions, camera motion, and dialogue, an overall soundscape of ambient and action sounds, and non-diegetic music; video editing uses a compact form of subject definitions, an edit instruction, and a summary (Appendix~\ref{app:training-prompt}). Reference images \(I_t\) provide persistent guidance on identity, appearance, and style across chunks, indexed to subjects in \(P_t\), and the first frame \(F_t\) anchors the initial composition. RGB video \(V_t\) supplies the source scene, performance, and temporal dynamics for editing, so that \(V_t\) with \(I_t\) lets the renderer alter a subject's appearance while retaining its motion and timing. Proxy video \(S_t\) provides explicit structural guidance---motion cues (2D skeletal tracks, 3D poses with instance masks), spatial cues (semantic masks, depth maps, line art), and geometric cues (coarse blockouts, reconstructed whitebox scenes, clay renders, Proxy-MVC views)---from which the renderer synthesizes appearance. For interactive spatial rendering, \(S_t\) is a 3D Gaussian scene rendered from the user's current viewpoint and updated continuously as the user moves, keeping the output viewpoint-consistent.

\paragraph{\textbf{Reference Sequence Construction.}}
The reference sequence at turn \(t\) is
\begin{equation}
  \mathcal{R}_t = \mathcal{C}(\mathcal{R}_{t-1},\Delta_t),
  \label{eq:gwm-reference-composition}
\end{equation}
where the composition function \(\mathcal{C}\) links subjects in the structured text to their visual references and carries forward all conditions unaffected by \(\Delta_t\). After the first turn, a request triggers replanning only if it changes the rendering goal or an active condition; otherwise \(\Delta_t\) is empty and the previous sequence remains active. The renderer switches to the revised sequence at a chunk boundary and uses cached audiovisual history to maintain continuity, while previously emitted chunks remain unchanged. A live video stream can supply new frames under the same plan.

\paragraph{\textbf{Task Composition.}}
The protocol supports seven tasks through different combinations and semantic roles of the same set of conditions, as summarized in Table~\ref{tab:gwm-reference-tasks}. For single-turn or offline use, the standalone conditioning planner (Appendix~\ref{app:training-prompt}) covers six underlying input schemas---separating reference-guided generation and editing by whether a source video is supplied---while multi-turn conversational avatars and live spatial rendering reuse the same conditioning primitives under the stateful Omni Planner.

\begin{table}[t]
  \centering
  \caption{
  \textbf{Task composition under the unified multimodal
  control protocol.}
  Different combinations and semantic roles of multimodal
  conditions enable a shared renderer to support seven tasks.
  AV denotes audiovisual content.
  }
  \label{tab:gwm-reference-tasks}
  \begingroup
  \ifdefined\microtypesetup
    \microtypesetup{protrusion=false}
  \fi
  \small
  \setlength{\tabcolsep}{3.5pt}
  \renewcommand{\arraystretch}{1.12}
  \begin{tabularx}{\linewidth}{
    @{}
    >{\raggedright\arraybackslash}p{.285\linewidth}
    >{\raggedright\arraybackslash}p{.190\linewidth}
    >{\raggedright\arraybackslash}X
    @{}
  }
  \toprule
  \textbf{Task}
  & \textbf{Conditions}
  & \textbf{Control Objective} \\
  \midrule

  Text-to-AV
  & \(P\)
  & Generate visual scenes and sounds specified by
    structured text. \\[1.4pt]

  Image-and-text-to-AV
  & \(P,F\)
  & Extend the initial composition with coherent motion, scenes
    and sounds. \\[1.4pt]

  Live video editing
  & \(P,V\)
  & Modify selected attributes while preserving the
    underlying source performance. \\[1.4pt]

  Reference-guided\newline generation and editing
  & \(P,I\) to generate\newline \(P,I,V\) to edit
  & Generate a new scene with the referenced appearance.
    \newline Transfer that appearance and subject to the source video.
    \\
    \addlinespace[5pt]

  Conversational avatars
  & \(P,I\) or \(P,F\)
  & Generate synchronized speech and action response while
    preserving speaker identity across dialogue turns.
    \\[1.4pt]

  Spatial video rendering
  & \(P,S\), optionally \(I\)
  & Render the scene from the user's dynamically
    changing viewpoint. \\[1.4pt]

  Proxy video rendering
  & \(P,S\), optionally \(F\)
  & Synthesize visual appearance following the layout,
    motion, and geometry of the proxy video. \\

  \bottomrule
  \end{tabularx}
  \endgroup
\end{table}

\subsection{Omni Streaming Renderer}
\label{sec:gwm-renderer}
We adapt MiniMax-H3~\cite{H3}, a bidirectional audiovisual diffusion transformer (DiT), into the causal Omni Streaming Renderer conditioned on the Stateful Multimodal Reference Sequence. We index turns by \(t\) and chunks by \(k\).
Given the Stateful Multimodal Reference Sequence \(\mathcal R_t\) and recent audiovisual history \(\mathcal H_{k-1}\), the renderer jointly denoises the video and stereo audio of each chunk in four steps from condition \(C_t[k]\).

\subsubsection{Problem Formulation and Model Overview}
\label{sec:gwm-renderer-overview}
At turn \(t\), the planner supplies one sequence \(\mathcal R_t\) for successive chunks \(k\).
We split \(P_t\) into an initial instruction \(P^0\) and event instructions \(P^e\). The initial instruction, initial reference images \(I_t\), and first frame \(F_t\) serve as global context that persists across chunks.
For each RGB or proxy video stream \(U\in\{V_t,S_t\}\), we read the interval \(U_k\) aligned with chunk \(k\).

\begin{figure}[t]
  \centering
  \includegraphics[width=\linewidth]{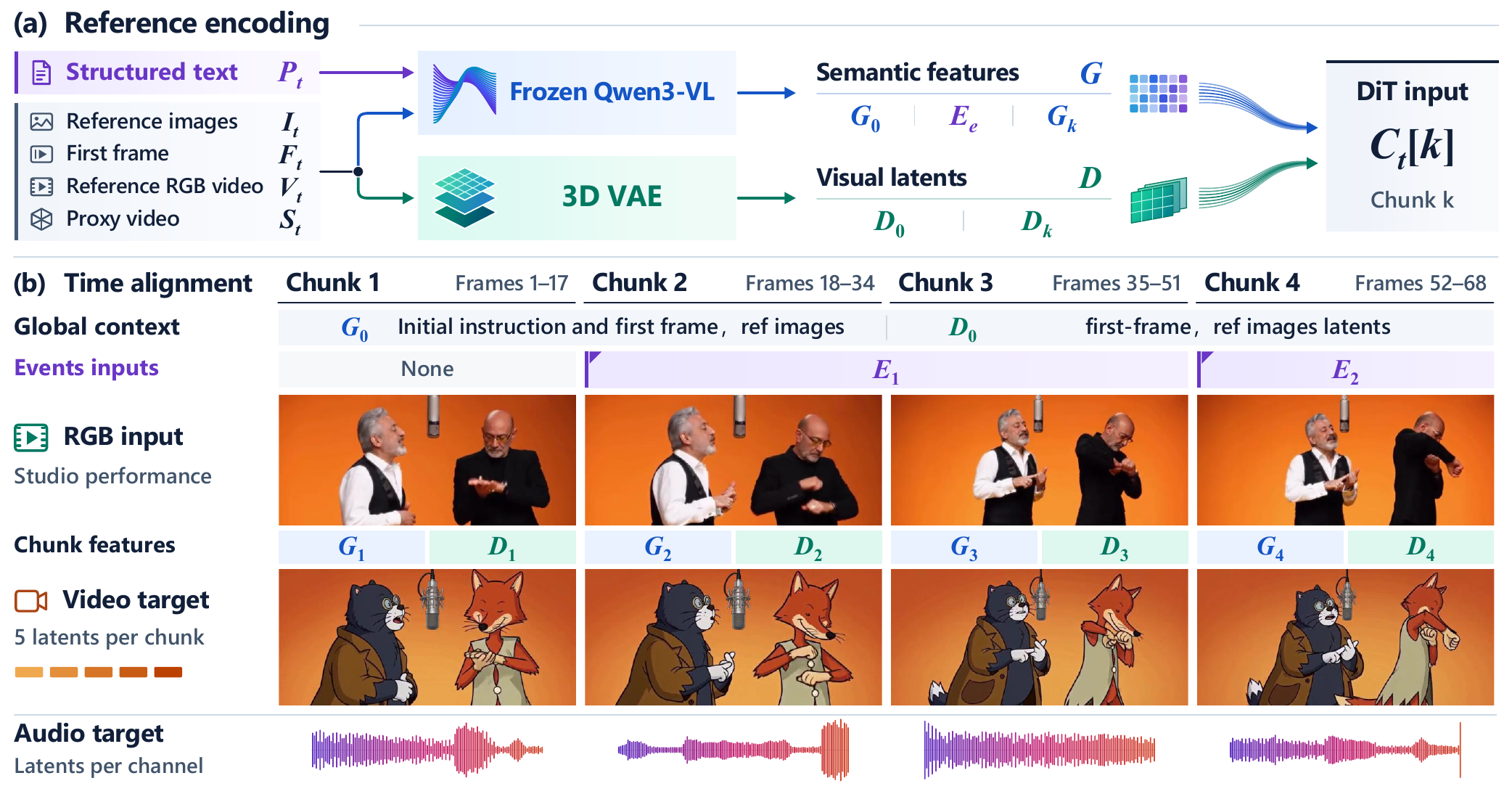}
  \caption{\textbf{Reference encoding and time alignment.} Text instructions yield only semantic features \(G\), whereas every visual input contributes to both \(G\) and visual latents \(D\). The initial instruction, reference images, and first frame serve as global context, while event instructions \(E\) change at chunks 2 and 4.}
  \label{fig:gwm-conditioning}
\end{figure}

\paragraph{\textbf{Reference encoding.}}
Both the semantic features \(G\) and the visual latents \(D\) enter the DiT as conditions (Figure~\ref{fig:gwm-conditioning}). Every reference image, first frame, RGB video, and proxy video passes through both encoders. The semantic features \(G\) come from a frozen Qwen3-VL encoder~\cite{bai2025qwen3} applied to the text and all available visual inputs. The 3D VAE maps the same visual inputs to latents \(D\) that retain local appearance, motion, and geometry.

Let \(B_t\) collect the initial reference images \(I_t\) and first frame \(F_t\). For each selected stream \(U\in\{V_t,S_t\}\), let \(U_k\) denote its \(k\)-th video interval. We separate the initial text instruction \(P^0\) in \(P_t\) from the event instruction \(P^e\). With \(\Phi\) denoting Qwen3-VL and \(\Psi\) the VAE encoder, we obtain
\begin{equation}
 \begin{aligned}
  G_0&=\Phi(P^0,B_t), &G_k&=\Phi(U_k), &
  E_e&=\operatorname{suffix}_e\!\left[\Phi(P^0\Vert P^e,B_t)\right],\\
  D_0&=\Psi(B_t), &D_k&=\Psi(U)[k]. &&
 \end{aligned}
 \label{eq:gwm-semantic}
\end{equation}

Each event is a separate suffix to the initial prompt. Retaining only its suffix states lets \(E_e\) depend on the initial scene without encoding earlier instructions.
To prevent future information from leaking into the semantic features, we run Qwen3-VL separately on each video interval with its original time offset, and the VAE encodes the same video frames.

\paragraph{\textbf{Chunk alignment.}}
At 24\,fps, chunk \(k\) covers five VAE latent frames. Reference and target videos share the same spatial grid and \(1\times2\times2\) patches. For each audio channel, the 40\,Hz audio latents occupy \([b_{k-1},b_k)\), where \(b_k=\lceil 40\cdot17k/24\rceil\). Rounding cumulative boundaries prevents drift between audio and video.

The active condition for chunk \(k\) is
\begin{equation}
 C_t[k]=\big[\,\underbrace{G_0,E_{e(k)},G_k}_{\text{semantic features }G}\,,\;
               \underbrace{D_0,D_k}_{\text{visual latents }D}\,\big],
 \label{eq:gwm-groups}
\end{equation}
where \(G_0\) denotes global context and \(e(k)\) denotes the active event.

\subsubsection{Interleaved Chunk-Causal Attention}
\label{sec:gwm-attention}

\begin{figure}[t]
  \centering
  \includegraphics[width=\linewidth]{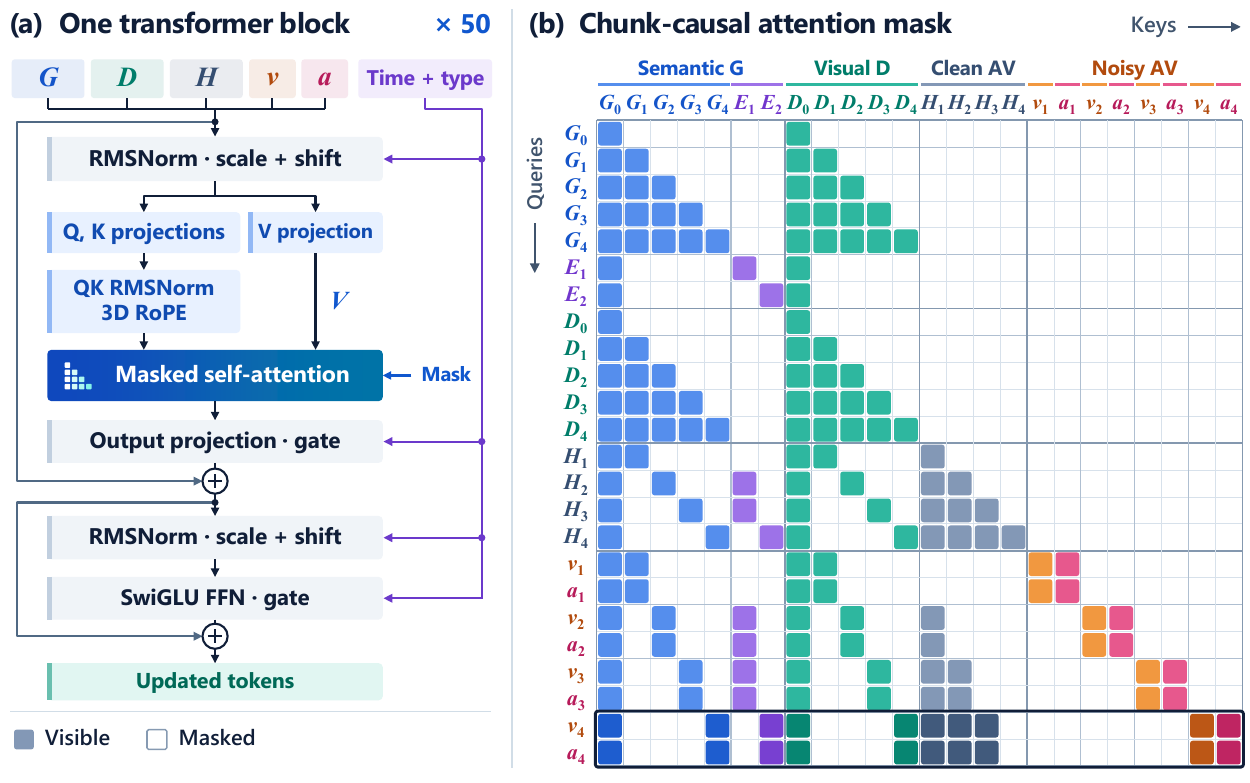}
  \caption{\textbf{Interleaved chunk-causal attention.}
  All DiT blocks share the same mask. Semantic features \(G\) and visual latents \(D\) constitute the global context \((G_0,D_0)\) and chunk-aligned reference conditions \((G_k,D_k)\).
\(E_e\) encodes the \(e\)-th event instruction.
For chunk \(k\), \(H_k\) denotes clean audiovisual history, while \(v_k\) and \(a_k\) denote target noisy video and audio latents, respectively. Each filled cell allows the row group to attend to the column group.
  The outlined queries \(v_4,a_4\) can read \(G_0,G_4,E_2,D_0,D_4,H_{1:3},v_4,a_4\).}
  \label{fig:gwm-attention}
\end{figure}

\paragraph{\textbf{Chunk-causal visibility.}}
Video and audio tokens attend bidirectionally within each chunk and causally across chunks (Figure~\ref{fig:gwm-attention}).
Let \(H_k\) and \(N_k=v_k\cup a_k\) denote the clean and noisy audiovisual tokens of chunk \(k\), respectively.
Beyond its own tokens, \(N_k\) can attend directly to at most seven preceding clean chunks and to \(C_t[k]\) (Eq.~\eqref{eq:gwm-groups}).
The latter comprises the global context \((G_0,D_0)\), the aligned condition chunk \((G_k,D_k)\) of each input video stream, and at most one active event instruction \(E_{e(k)}\).

Let \(\mathcal V(Y)\) denote the keys visible to queries in \(Y\).
A range \(i{:}j\) denotes a union of token groups, empty if \(i>j\).
With \(\ell_k=\max(1,k-7)\) and \(C_t[k]\) viewed as a set of tokens, the teacher-forcing mask is
\begin{equation}
 \begin{aligned}
  \mathcal V(G_i)=\mathcal V(D_i)&=G_{0:i}\cup D_{0:i}, &
  \mathcal V(E_e)&=G_0\cup D_0\cup E_e,\\
  \mathcal V(H_k)&=C_t[k]\cup H_{1:k},&
  \mathcal V(N_k)&=C_t[k]\cup H_{\ell_k:k-1}\cup N_k .
 \end{aligned}
 \label{eq:gwm-mask}
\end{equation}
Neither \(H_k\) nor any other noisy chunk is visible to \(N_k\).
During replay and streaming, clean queries also use the sliding window, replacing \(H_{1:k}\) in Eq.~\eqref{eq:gwm-mask} with \(H_{\ell_k:k}\).

Global tokens attend only within the global context. The aligned pair \(G_k,D_k\) can draw on the current and earlier video intervals.
Both the semantic refiner and the DiT enforce these restrictions to prevent future source frames from leaking through the conditioning paths.

\paragraph{\textbf{Instruction timing.}}
We interleave event instructions with audiovisual chunks on the rotary time axis~\cite{su2024roformer}.
If event \(e\) starts at chunk \(s_e\), its \(L_e\) tokens occupy positions \(r_{s_e}-L_e,\ldots,r_{s_e}-1\), immediately before the chunk's temporal origin \(r_{s_e}\).
Only the most recent event instruction that has taken effect is directly visible to \(N_k\).
The initial instruction in \(G_0\) remains visible across switches, and earlier edits can persist through the audiovisual history.

\subsubsection{Segmented KV Cache and Sliding-Local RoPE}
\label{sec:inf-kv-runtime}

\begin{samepage}
We use an eight-chunk sliding window for audiovisual generation.
The current chunk \(N_k\) occupies one slot, leaving up to seven clean chunks of history
\(\mathcal H_{k-1}=H_{\ell_k:k-1}\), where \(\ell_k=\max(1,k-7)\).
At 17 frames (5 latents) per chunk and 24\,fps, the renderer has direct access to at most 119 preceding frames (\(4.96\)~s) and the corresponding audio.
The global context and active instruction remain visible as the window advances.
\par\end{samepage}

\begin{figure}[t]
  \centering
  \includegraphics[width=\linewidth]{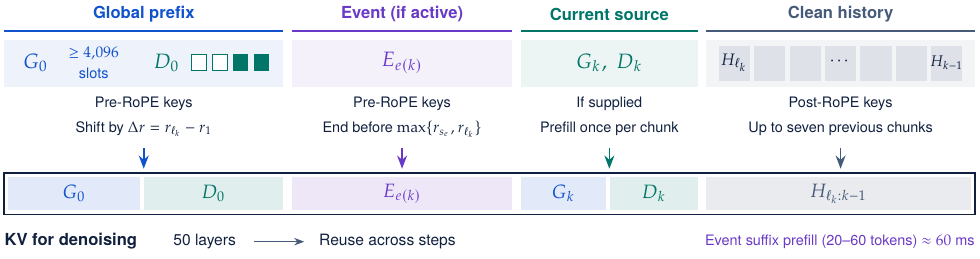}
  \caption{\textbf{Segmented KV cache for an eight-chunk window.}
  Each layer assembles the available segments once per chunk and reuses them across the denoising steps.
  Global and event keys rotate according to Eq.~\eqref{eq:gwm-event-position}, while history keys retain their rotation.
  The event suffix prefill time is measured with audio denoising disabled (Table~\ref{tab:inf-interaction}).}
  \label{fig:inf-attention-interaction}
\end{figure}

\paragraph{\textbf{Segmented KV cache.}}
The condition and clean-history tokens have fixed timesteps and cannot attend to \(N_k\) (Eq.~\eqref{eq:gwm-mask}).
We can therefore reuse their keys and values (KV) across the denoising steps of chunk \(k\).
Each of the 50 DiT layers stores the global context \((G_0,D_0)\), active event instruction \(E_{e(k)}\), aligned source pair \((G_k,D_k)\), and clean history in separate cache segments (Figure~\ref{fig:inf-attention-interaction}).
For live video, we prefill each new source pair once at the start of the chunk.
After denoising, one forward pass over the final estimate commits \(H_k\) to the history, evicting the oldest chunk if the seven history slots are full.

\paragraph{\textbf{Sliding-local RoPE.}}
The rotary offsets between the current chunk and its history depend only on their relative positions~\cite{su2024roformer}.
We keep both at their absolute coordinates and cache each history key once, in its \textit{post-RoPE} form.
We store the global prefix and active event keys in their \textit{pre-RoPE} form so that we can adjust their temporal positions without rerunning the DiT. The values remain unchanged.

Let \(r_i\) denote the temporal origin of chunk \(i\).
We shift all global prefix positions by \(\Delta r\). When an event \(e=e(k)\) is active, we place its \(j\)-th token at \(\widetilde r_{e,j}^{(k)}\), where
\begin{equation}
  \Delta r = r_{\ell_k}-r_1,\qquad
  \widetilde r_{e,j}^{(k)} = \max\{r_{s_e},r_{\ell_k}\}-L_e+j,
  \qquad 0\leq j<L_e .
  \label{eq:gwm-event-position}
\end{equation}
Starting at \(k=9\), the global prefix advances with the left edge of the window.
The event retains its original position while \(s_e\geq\ell_k\).
Once \(s_e<\ell_k\), we place its tokens immediately before the oldest retained chunk.

\paragraph{\textbf{In-place reference updates.}}
For live and reference-guided video editing, we reserve at least \(4{,}096\) semantic positions for \(G_0\) and four right-aligned visual slots for \(D_0\) before the first chunk.
When the planner revises \(P^0\) or replaces one to four reference images in \(I_t\) within this capacity, we refresh the global prefix at the next chunk boundary.
For a fixed window origin, these edits leave all subsequent positions unchanged and avoid rebuilding the history cache at each prompt switch (cf.~\cite{longlive2025}).
We optionally clear the history for hard scene cuts.
We train with one to nine references. Switching to more than four images requires a new session.

\paragraph{\textbf{Incremental events.}}
In text- and image-conditioned streams with a fixed global prefix and no source video (Text-to-AV and Image-and-text-to-AV in Table~\ref{tab:gwm-reference-tasks}), a new event replaces only the active instruction suffix.
We reuse the \mbox{Qwen3-VL} prefix cache to encode the new suffix.
Since \(E_e\) attends only to \(G_0,D_0\) and itself (Eq.~\eqref{eq:gwm-mask}), only the suffix needs a fresh prefill through all 50 DiT layers.
The history cache remains intact. Table~\ref{tab:inf-interaction} reports the prefill latency for suffixes of 20--60 tokens.

\input{sections/progressive_training}

\subsection{Real-Time Serving and Spatial Rendering}
\label{sec:streaming-inference}

At 24~fps, a 17-frame chunk provides \(B=17/24\text{ s}\simeq708.3\text{ ms}\) of playback.
The 33B Omni Streaming Renderer (Section~\ref{sec:gwm-renderer}) denoises five latent video frames in four steps in steady state (Eq.~\eqref{eq:gwm-rollout}).
We time host preparation \(T_k^{\mathrm{host}}\), worker conditioning and denoising before the gather \(T_k^{\mathrm{DiT}}\), and the host call from dispatch through gather and synchronized unpacking \(T_k^{\mathrm{call}}\).
Our median pipeline time is
\begin{equation}
  T = \operatorname{median}_{k}\,
      \max\!\bigl\{T_k^{\mathrm{host}},\; T_k^{\mathrm{DiT}},\; T_k^{\mathrm{call}}\bigr\}.
  \label{eq:inf-pacing}
\end{equation}
Here \(B/T\) measures headroom against the playback budget, while output decoding overlaps the next chunk and adds to client latency \(L\) (Section~\ref{sec:exp-inference}) rather than \(T\).
Sections~\ref{sec:inf-disagg-pipeline}--\ref{sec:inf-kernels-runtime} detail the disaggregated runtime, lightweight media path, and serving-time DiT optimizations that keep \(T\) within the real-time budget, and Section~\ref{sec:inf-hybrid-render} builds on this serving stack to support low-latency 6-DoF interactive VR deployment via hybrid 3DGS--video rendering.

\subsubsection{Disaggregated Streaming Runtime}
\label{sec:inf-disagg-pipeline}

\begin{figure}[t]
  \centering
  \includegraphics[width=\textwidth]{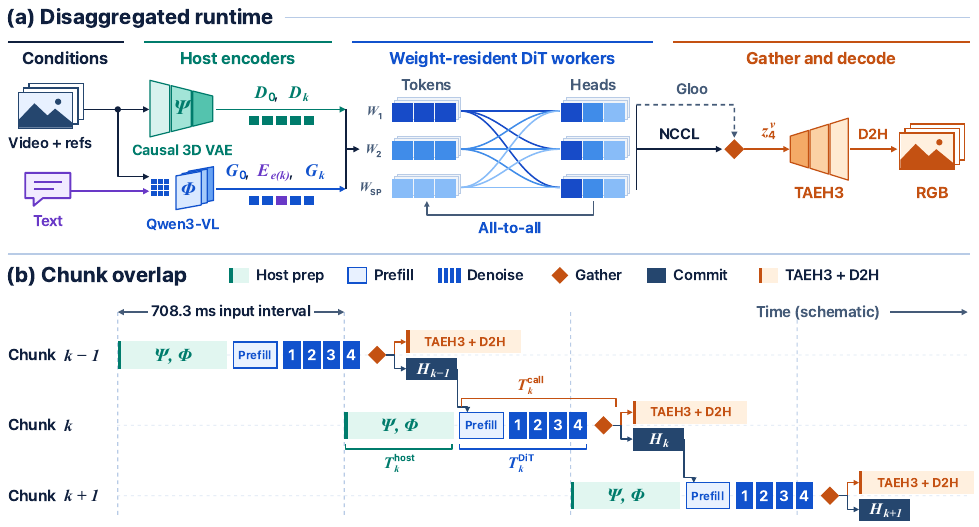}
  \caption{\textbf{Disaggregated streaming runtime and chunk overlap.}
  (a)~Visual inputs enter both \(\Psi\) and \(\Phi\), producing \(D_0,D_k\) and \(G_0,E_{e(k)},G_k\) (Eq.~\eqref{eq:gwm-semantic}); text enters \(\Phi\) only.
  Weight-resident DiT workers \(W_1,\ldots,W_{\mathrm{SP}}\) switch between token and head partitions via all-to-all exchanges, signal completion over CPU Gloo (dashed), and return the clean video estimate \(z_4^v\) via NCCL (solid) for TAEH3 decoding and device-to-host (D2H) transfer.
  (b)~Schematic schedule at 24~fps; vertical guides mark the \(708.3\text{ ms}\) input interval and brackets mark the overlapping timers of Eq.~\eqref{eq:inf-pacing} on chunk \(k\).
  After the gather, TAEH3 decoding and D2H transfer proceed while workers commit the clean history \(H_k\), which only the prefill of chunk \(k{+}1\) awaits.}
  \label{fig:inf-disagg-pipeline}
\end{figure}

\paragraph{\textbf{Device placement.}}
Following disaggregated serving~\cite{zhong2024distserve,patel2024splitwise}, we separate the host GPUs that encode and decode media from the diffusion transformer (DiT)~\cite{peebles2023scalable} workers \(W_1,\ldots,W_{\mathrm{SP}}\) that retain the renderer weights (Figure~\ref{fig:inf-disagg-pipeline}a).
Ulysses sequence parallelism~\cite{jacobs2023deepspeed,fang2024xdit} partitions tokens across the \(\mathrm{SP}\) workers: one all-to-all exchange gives each worker all tokens for \(56/\mathrm{SP}\) of the 56~attention heads, and a second exchange restores the attention output to the token partition.
With one host GPU, the native causal 3D VAE encoder \(\Psi\) and Qwen3-VL \(\Phi\)~\cite{bai2025qwen3} of Eq.~\eqref{eq:gwm-semantic} run in sequence; with two host GPUs, they run in parallel on separate devices, and the lightweight output decoder shares the device running \(\Phi\).
This placement limits contention between compute-intensive stages (Table~\ref{tab:inf-interaction}).
Section~\ref{sec:inf-hybrid-render} adapts the allocation for a fixed camera by reusing depth encodings and dedicating one GPU to 3D Gaussian Splatting (3DGS)~\cite{kerbl20233d}.

\paragraph{\textbf{Gather and history update.}}
While DiT workers render chunk \(k\), host GPUs can prepare chunk \(k{+}1\) and decode chunk \(k{-}1\)~\cite{feng2025streamdiffusionv2} (Figure~\ref{fig:inf-disagg-pipeline}b).
Posting an NCCL gather early can occupy streaming multiprocessors (SMs) needed for source encoding, so workers first signal completion over CPU Gloo~\cite{li2020pytorch} before the host posts the GPU gather.
After the fourth steady-state step, the gather returns \(z_4^v{=}\widehat{X}_3^v\) (Eq.~\eqref{eq:gwm-rollout}) and releases chunk \(k\) to output decoding.
Workers then execute one clean pass to commit \(H_k\); only the prefill of chunk \(k{+}1\) awaits \(H_k\), so the commit overlaps decoding and next-chunk preparation.

\subsubsection{Lightweight Media Path}
\label{sec:inf-media-path}

\paragraph{\textbf{Output decoding.}}
In our one-node offline test at \(1344{\times}768\), native causal 3D VAE decoding alone exceeds the \(708.3\text{ ms}\) playback budget (Section~\ref{sec:exp-inference}).
Live streams therefore decode output latents with TAEH3~\cite{bohan2026taehv}, a lightweight streaming decoder in the same latent space, reserving native decoding for offline export.
The optimized path replays TAEH3 as a CUDA graph and copies decoded RGB frames asynchronously into a ring of pinned host buffers via device-to-host (D2H) transfers.

\paragraph{\textbf{Source encoding.}}
We encode each 17-frame source chunk with \(\Psi\) untiled at full resolution, avoiding tile seams and overlap recomputation, and compile this fixed-shape path with \texttt{torch.compile}~\cite{ansel2024pytorch} to fuse group normalization and SiLU activations; reference images pass through the uncompiled native encoder on session initialization or edits.
Section~\ref{sec:exp-inference} also evaluates the TAEH3 encoder for live source chunks while keeping reference images on \(\Psi\).
When source encoding paces Eq.~\eqref{eq:inf-pacing}, fewer denoising steps shorten DiT computation while leaving pipeline time nearly unchanged.

\filbreak
\subsubsection{Serving-Time DiT Block and Graph Replay}
\label{sec:inf-kernels-runtime}

\begin{figure}[t]
  \centering
  \includegraphics[width=\textwidth]{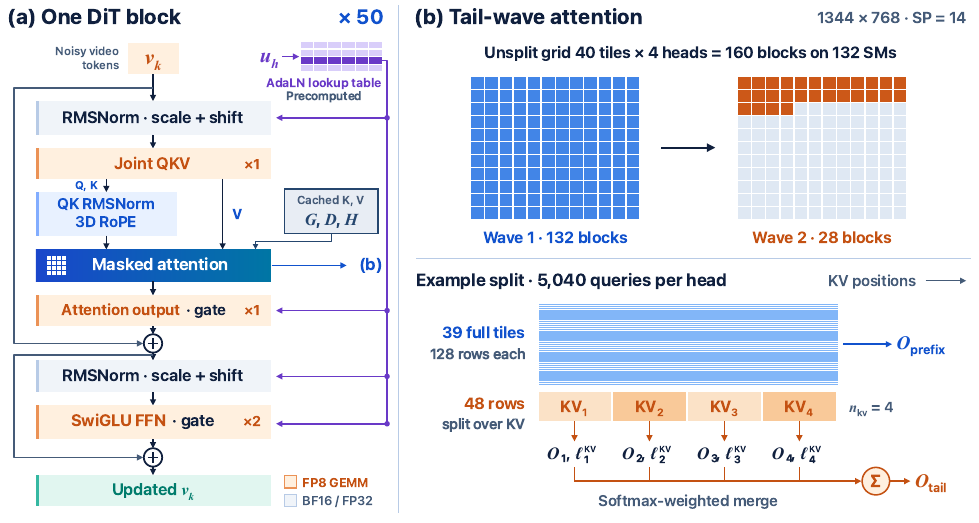}
  \caption{\textbf{Serving-time DiT block and tail-wave attention splitting.}
  (a)~One of the 50~blocks during video denoising (audio tokens \(a_k\) omitted).
  Noisy video tokens \(v_k\) supply queries as well as current keys and values; semantic features \(G\) (including the active event), visual latents \(D\) (Eq.~\eqref{eq:gwm-groups}), and clean history \(H\) enter the masked attention of Eq.~\eqref{eq:gwm-mask} as cached keys and values.
  Orange blocks mark the four FP8 GEMMs per block; normalizations, RoPE, and precomputed AdaLN tables remain in BF16/FP32.
  (b)~At \(1344{\times}768\) and \(\mathrm{SP}{=}14\), the unsplit launch has \(40{\times}4{=}160\) blocks per worker on 132~SMs (28~blocks in Wave~2 under one block per SM).
  The example keeps 39~full 128-row tiles per head for \(O_{\text{prefix}}\) and splits the remaining 48~queries across \(n_{\mathrm{kv}}{=}4\) KV intervals whose partial outputs \(O_i,\ell_i^{\mathrm{KV}}\) merge into \(O_{\text{tail}}\) via Eq.~\eqref{eq:inf-lse-merge}.}
  \label{fig:inf-dit-kernels}
\end{figure}

\paragraph{\textbf{AdaLN lookup tables.}}
In each of the 50~DiT blocks, adaptive layer normalization (AdaLN) applies scales and shifts after RMSNorm and gates the attention and feed-forward residuals (Figure~\ref{fig:inf-dit-kernels}a).
Together, the 50~timestep projections hold \(50(2{,}688{+}1)\cdot 96{,}768\simeq 13.0\) billion parameters including biases, roughly \(40\%\) of the nominal 33B renderer.
Building on timestep projection sharing~\cite{chen2024pixartalpha} and AdaLN caching~\cite{streamrenderh3_2026}, we tabulate these projections at startup for every timestep of the supported schedules---including the steady-state four-step schedule of Eq.~\eqref{eq:gwm-rollout}, the eight-step opening-chunk schedule (Table~\ref{tab:baseline-sampling}), and a two-step variant, plus fixed condition and clean-history timesteps.
Each schedule point \(u_h\) selects the modulation values for \(\tau_m=1-\sigma_m(u_h)\) (Eq.~\eqref{eq:gwm-clock}); releasing the projections frees \(24.2\text{ GiB}\) of BF16 weights per worker.

\paragraph{\textbf{Selective FP8.}}
After merging the distillation LoRA adapters~\cite{hu2022lora} at load time, we apply per-module precision selection~\cite{li2026solvideoinferenceengine} and quantize the weights of six linear projections per DiT block to FP8 (E4M3)~\cite{micikevicius2022fp8} with static per-row weight scales and dynamic per-token activation quantization.
Combining the query, key, and value projections leaves four FP8 general matrix multiplications (GEMMs) per block: the joint QKV projection, the attention output projection, and the fused SwiGLU~\cite{shazeer2020glu} gate--up and down feed-forward (FFN) projections.
Fused kernels apply AdaLN modulation and gated residuals.
Qwen3-VL, the semantic refiner, embeddings, normalizations (including query--key RMSNorm), 3D rotary position embeddings (RoPE), and the AdaLN lookup tables remain in BF16 or FP32.

\paragraph{\textbf{Tail-wave attention splitting.}}
At \(1344{\times}768\), the \(16{\times}\) spatial VAE stride and \(1{\times}2{\times}2\) patching yield \(42{\times}24\) tokens per latent frame, so five latent frames produce \(5{\times}42{\times}24{=}5{,}040\) video queries per head.
With 128-row query tiles in FlashAttention-3~\cite{dao2024flashattention2,shah2024flashattention3}, the unsplit launch has 40~tiles per head whose final tile holds 48~rows.
At \(\mathrm{SP}{=}14\) (four heads per worker), each worker launches \(40{\times}4{=}160\) blocks on the 132~SMs of an H200, leaving 28~blocks in Wave~2 under one block per SM (Figure~\ref{fig:inf-dit-kernels}b); at \(\mathrm{SP}{=}7\) (eight heads), 320~blocks leave 56~blocks in Wave~3.
Adapting Flash-Decoding~\cite{dao2023flashdecoding}, we keep a tile-aligned query prefix intact to compute \(O_{\text{prefix}}\) and replicate the remaining query rows across \(n_{\mathrm{kv}}\in\{2,3,4,6,8\}\) disjoint, contiguous intervals \(\mathrm{KV}_1,\ldots,\mathrm{KV}_{n_{\mathrm{kv}}}\) covering the visible keys and values within one variable-length call.
For each suffix query and head, interval \(i\) returns a normalized partial output \(O_i\) and the log-sum-exp \(\ell_i^{\mathrm{KV}}\) of its attention scores, and online softmax~\cite{milakov2018online} recombines them into
\begin{equation}
  O_{\text{tail}} = \sum_{i=1}^{n_{\mathrm{kv}}} \exp\!\Bigl(\ell_i^{\mathrm{KV}} - \operatorname{logsumexp}_{j=1}^{n_{\mathrm{kv}}} \ell_j^{\mathrm{KV}}\Bigr)\, O_i,
  \label{eq:inf-lse-merge}
\end{equation}
which appends below \(O_{\text{prefix}}\) in query order.
For each shape, the auto-tuner retains the unsplit kernel unless a candidate has maximum absolute error at most \(10^{-2}\) on the tuning inputs and runs in strictly less than \(97\%\) of the unsplit time.

\paragraph{\textbf{Graph replay across resolutions and edits.}}
We capture all 50~DiT denoising blocks as one CUDA graph per captured token shape over a fixed-address KV buffer shared across shapes~\cite{streamrenderh3_2026}.
Because buffer addresses remain fixed while lengths, slot indices, and modulation vectors update in place, a prefix update or event suffix prefill (Section~\ref{sec:inf-kv-runtime}) preserves the denoising graph when the shape stays fixed, and a returning aspect ratio replays its graph without recapture while it remains cached.
\FloatBarrier

\subsubsection{Hybrid 3DGS--Video Rendering}
\label{sec:inf-hybrid-render}

\begin{figure}[t]
    \centering
    \includegraphics[width=0.90\linewidth]{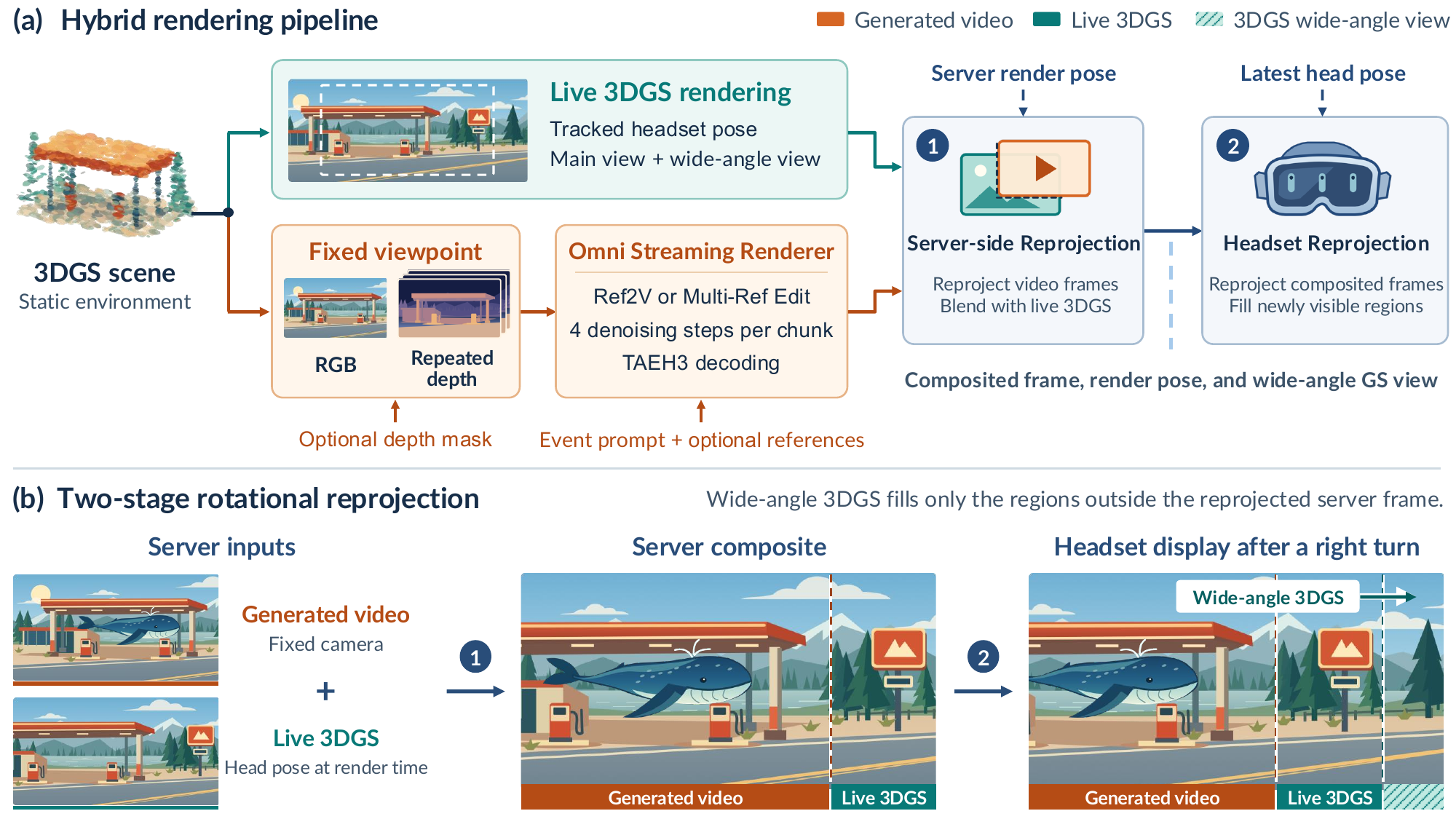}
    \caption{\textbf{Hybrid 3DGS--video rendering.}
    \textbf{(a) Hybrid rendering pipeline.} 3DGS continuously renders the environment from the tracked headset pose and provides RGB and depth from a fixed viewpoint for event generation.
    \textbf{(b) Two-stage rotational reprojection.} The server renders central and wide-angle 3DGS views from the same camera pose and reprojects the generated video into the central view. It transmits the composited frame, the wide-angle view, and the corresponding render pose to the headset. At each display refresh, the headset reprojects the composite using the latest head pose. If the viewer turns right before the next server frame arrives, the wide-angle view fills the newly exposed region on the right (hatched).}
    \label{fig:inf-hybrid-render}
\end{figure}

Interactive virtual reality (VR) requires low-latency navigation through 3D scenes with six degrees of freedom (6-DoF) and on-demand generation of dynamic events.
Building on the streaming inference infrastructure in Section~\ref{sec:inf-disagg-pipeline}, we combine real-time 3D Gaussian Splatting (3DGS) with the four-step Omni Streaming Renderer.
As shown in Figure~\ref{fig:inf-hybrid-render}a, 3DGS continuously renders the static environment from the current headset pose, while the video renderer generates user-triggered events from a fixed camera pose.

We use two stages of rotational reprojection to maintain spatial alignment during playback and respond promptly to head motion (Figure~\ref{fig:inf-hybrid-render}b).
The server uses the rotation from the fixed camera orientation to the current headset orientation to reproject each decoded video frame into the user's view.
It smoothly blends the video edges into the live 3DGS rendering and uses 3DGS alone outside the video's field of view.
Users can freely turn their heads in place during playback.
When the event ends or the user moves away from that viewpoint, the system fades out the video and restores 6-DoF navigation.

At each display refresh, the headset uses WebXR to reproject the most recently received composite frame using the change in head orientation since that frame was rendered.
This compensates for head motion during rendering and transmission.
The server also provides a wide-angle 3DGS rendering of the periphery to fill newly visible regions as the user turns.
This decouples the response to head rotation from both the server's frame rate and the video generation cycle, so users can look around with low latency while waiting for the next chunk.

\paragraph{\textbf{Fixed-camera conditioning and task selection.}}
Unintended camera translation, rotation, or zoom can misalign the generated background with the surrounding 3D scene and disrupt visual continuity.
To reduce camera drift, we repeat the depth map from the target viewpoint over time, forming a depth control sequence with a constant spatial layout.
TI2V and Multi-Ref Gen (reference-guided generation) accept only text and images.
We use Ref2V (proxy video rendering) and Multi-Ref Edit (reference-guided editing) because both accept video to anchor scene geometry.
For each task, we use prompt engineering to structure event descriptions in the same format used during training.

Without character references, we use Ref2V and supply the scene RGB image at the target viewpoint as the first frame (Figure~\ref{fig:case-ref2v}).
To introduce a new subject, we retain the full depth map as a reference for spatial layout and scale.
To animate an existing static subject, we zero the depth inside the user-selected mask (\textit{masked depth}) before constructing the control sequence, preserving the original RGB image and the surrounding depth.
With character references, we switch to Multi-Ref Edit (Figure~\ref{fig:case-multiref-edit}).
The unmasked depth sequence serves as the source video, the scene RGB image at the target viewpoint specifies the environment's appearance, and one or more reference images specify the character's identity and appearance.

\paragraph{\textbf{Inference optimizations for hybrid rendering.}}
The native causal 3D VAE encodes 17-frame clips independently, duplicating work on the repeated frames of a fixed-camera depth sequence.
We encode only the first depth clip per request and cache its posterior parameters.
We reuse these parameters for each subsequent clip that matches the first pixel for pixel.
We concatenate the parameters in temporal order before sampling the full latent sequence.
Given the same random draws, the resulting latents are identical to those obtained by encoding every clip independently.
For the 175-frame depth sequence used in deployment, this reduces depth encoding calls from 11 to 1 per request (\(90.9\%\) fewer calls).

For deployment, we keep the GPU allocation and 14-way Ulysses sequence parallelism from Section~\ref{sec:inf-disagg-pipeline}, with one change: one of the two remaining H200 GPUs is dedicated to 3DGS rasterization and compositing, so that free-viewpoint navigation does not slow down due to contention with video inference. The other H200 hosts the remaining components, including \texttt{Qwen3-VL} feature extraction, VAE condition encoding, and \texttt{TAEH3} decoding.

%% file: sections/progressive_training.tex
\subsubsection{Progressive Training}
\label{sec:gwm-renderer-training}
\begin{figure}[t]
  \centering
  \includegraphics[width=\linewidth]{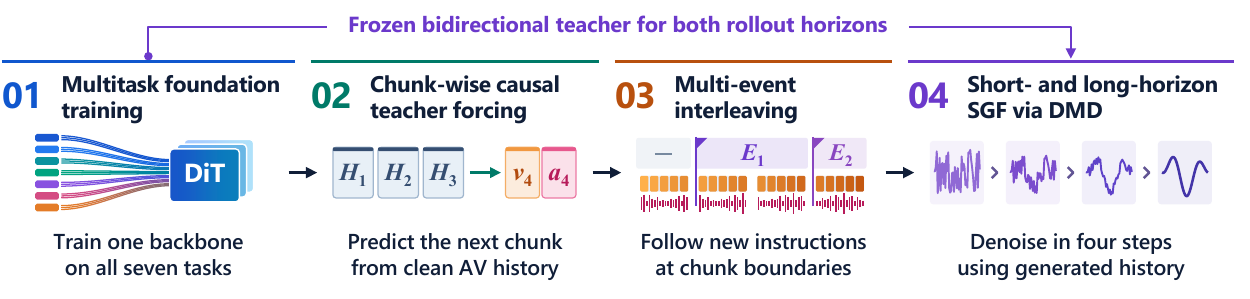}
  \caption{\textbf{Progressive training of the Omni Streaming Renderer.} The diffusion transformer (DiT) denoises video \(v_4\) and audio \(a_4\) given clean audiovisual (AV) history \(H_1\)--\(H_3\). \(E_1\) and \(E_2\) denote successive instructions. Stage~4 combines Self Gradient Forcing (SGF) with distribution matching distillation (DMD). At inference, the student generates synchronized video and stereo audio in four denoising steps per chunk.}
  \label{fig:gwm-training}
\end{figure}

The Omni Streaming Renderer generates video and synchronized stereo audio in four denoising steps per chunk. When a user changes an instruction, the renderer must respond at the next chunk boundary while continuing the motion and sound already in progress. The student is a causal diffusion transformer (DiT) trained first on recorded audiovisual (AV) history. In the final stage, Self Gradient Forcing (SGF) exposes the student to its own predictions, while distribution matching distillation (DMD) provides supervision from a frozen teacher and a learned critic (Figure~\ref{fig:gwm-training}).

\paragraph{\textbf{Stage 1. Multitask foundation training.}}
The teacher builds on MiniMax-H3~\cite{H3}. Generation, editing, and rendering tasks share low-rank adapters~\cite{hu2022lora} on the attention and feed-forward projections, trained jointly by conditional flow matching. Given a Stateful Multimodal Reference Sequence, the teacher denoises video and stereo audio together. Bidirectional attention lets each modality draw on the other across the entire clip.

\begin{samepage}
\paragraph{Coupled audiovisual flow matching.}
Video and audio share one draw \(u\sim\mathcal U(0,1)\) per clip. The shifts \(s_v=12\) for video and \(s_a=3\) for audio map \(u\) to a different noise level for each modality \(m\in\{v,a\}\). With clean latents \(X^m\) and independent standard Gaussian noise \(\epsilon^m\), the noisy latents are
\begin{equation}
 \sigma_m(u)=\frac{s_m u}{1+(s_m-1)u},\qquad
 \tau_m=1-\sigma_m(u),\qquad
 z^m=\tau_m X^m+(1-\tau_m)\epsilon^m .
 \label{eq:gwm-clock}
\end{equation}
Time \(\tau_m\) increases toward clean data, so the target velocity is \(X^m-\epsilon^m\). Only target latents contribute to the loss. Clips without a soundtrack provide video supervision alone.
\end{samepage}

\paragraph{Single-pass guidance.}
The teacher learns to predict a text-guided velocity in one forward pass~\cite{tang2025modelguidance,lynnrealomni}. During training, \(f_m^+\) and \(f_m^-\) denote predictions with and without the text instruction. Both passes use identical visual references and noisy targets. The guidance scale \(\gamma_m\) depends on the task and modality. The loss for modality \(m\) is the mean squared error (MSE)
\begin{equation}
 \mathcal L_m =
 \operatorname{MSE}\!\left(
   \frac{f_m^++(\gamma_m-1)\operatorname{sg}(f_m^-)}{\gamma_m},\, X^m-\epsilon^m
 \right),
 \label{eq:gwm-guidance}
\end{equation}
where \(\operatorname{sg}\) is the stop-gradient operator. This trains the conditional prediction toward \(f_m^-+\gamma_m(X^m-\epsilon^m-f_m^-)\). Only the conditional pass is needed when scoring student samples.

\paragraph{\textbf{Stage 2. Chunk-wise causal teacher forcing.}}
The student must generate each chunk before future frames and audio are available. Dual-stream teacher forcing~\cite{causalforcing} allows training on all chunks in parallel under this constraint. A clean copy of each audiovisual chunk provides history for later chunks. A noisy copy at the same positions serves as the denoising target.

Under the mask in Section~\ref{sec:gwm-attention}, video and audio tokens can attend to one another throughout the current chunk. Each noisy chunk has direct access to at most seven preceding clean chunks. Its own clean copy and future chunks remain hidden. The noisy copies share one draw of \(u\) per clip, and only these copies contribute to the velocity loss.

\paragraph{Conditioning across denoising steps.}
In the bidirectional teacher, Qwen features inherit the video timestep. During streaming, the current chunk passes through four noise levels while the instruction stays fixed. We assign the Qwen features a constant timestep of \(0\) during causal training and inference. This lets the renderer reuse the keys and values of unchanged conditions across all four steps.

\paragraph{\textbf{Stage 3. Multi-event interleaving.}}
A single instruction can teach the renderer what to generate, but it gives no example of when to revise an ongoing action. Consider a performer who is asked to turn toward the camera midway through a shot. The pose at the switch depends on the preceding action. Training on the second instruction in isolation would discard the motion that the renderer needs to continue.

We mix single-instruction clips with audiovisual sequences in which the instruction changes over time. Before encoding, consecutive video segments and their corresponding waveforms are joined at the same boundaries. Each instruction change takes effect at the nearest chunk boundary. Training windows span the switch so that the student sees both the preceding action and the response to the new instruction.

At the first chunk \(s_e\) of event \(e\), the new instruction suffix \(E_e\) replaces the previous suffix in the visible context. The initial prompt and global references remain visible, and the clean history carries the preceding motion and sound across the boundary. The velocity loss covers noisy targets on both sides of the switch. During audiovisual fine-tuning, Eq.~\eqref{eq:gwm-guidance} also guides the student's audio predictions, while \(\gamma_v=1\) for video.

\paragraph{\textbf{Stage 4. Short- and long-horizon distillation.}}
Teacher forcing supplies recorded history for each chunk. At inference, the student conditions on its own predictions, so errors can propagate across chunks. With SGF~\cite{zhuang2026self}, the student generates its own history during training. DMD~\cite{yin2024one,yin2024improved} uses a frozen bidirectional audiovisual teacher and a critic initialized from the same weights. The critic learns to denoise the student's outputs.

\paragraph{Four-step rollout and gradient replay.}
Each chunk starts from independent Gaussian noise. The two modalities follow the shared grid \((u_0,\ldots,u_4)=(1,5/7,3/7,1/7,0)\). Given the current noisy latents \(z_h=(z_h^v,z_h^a)\), the active conditions \(C_t[k]\), and generated history \(\mathcal H_{k-1}\), the student predicts a clean endpoint for each modality and adds fresh noise at the next level according to
\begin{equation}
 \begin{aligned}
 \widehat X_h^m &= z_h^m+\sigma_m(u_h)
      f_\theta^m\!\left(z_h,u_h;C_t[k],\mathcal H_{k-1}\right), \\
 z_{h+1}^m &= \big(1-\sigma_m(u_{h+1})\big)\widehat X_h^m
                 +\sigma_m(u_{h+1})\epsilon_{h+1}^m,\qquad h=0,\ldots,3 .
 \end{aligned}
 \label{eq:gwm-rollout}
\end{equation}

Each rollout uses a single replay step \(h\), sampled uniformly from the four denoising steps. For every chunk, the student saves the input to step \(h\) and completes all four steps without gradients. It always writes the final estimate \(\widehat X_3^m\) to history, just as it does during inference.

During replay, the student recomputes the history keys and values from the detached final estimates and repeats step \(h\) with gradients enabled. Losses on later chunks can thus update how the student encodes earlier chunks without backpropagating through their generation.

\paragraph{Matching the scoring noise to the denoising step.}
Only the last of the four predictions in Eq.~\eqref{eq:gwm-rollout} enters the stream, but any one of them can serve as a target for the critic. Suppose the first estimate of a soundtrack contains a faint ringing tone that disappears by the fourth step. Adding very little noise to the first estimate would present the critic with a nearly clean example of a sound the student later removes.

We therefore draw the scoring time \(s\) from the interval traversed by the replayed step \(h\)~\cite{lynnrealomni}. Let \(y^m=\widehat X_h^m\) denote the estimate recomputed during replay. Video and audio share the same draw \(s\sim\mathcal U(\mathcal I_h)\), with independent Gaussian noise \(\eta^m\sim\mathcal N(0,I)\) for each modality. The resulting noisy input is
\begin{equation}
 \begin{aligned}
 \mathcal I_h &=(u_{h+1},u_h)\cap\{s:0.02<\sigma_v(s)<0.99\},\\
 \widetilde z^m&=(1-\sigma_m(s))\,\operatorname{sg}(y^m)+\sigma_m(s)\eta^m .
 \end{aligned}
 \label{eq:gwm-score}
\end{equation}
Only the final prediction can be scored with \(s<1/7\). Section~\ref{sec:ablation-scoring-interval} examines the effect on the generated soundtrack.

The critic learns the velocity \(\operatorname{sg}(y^m)-\eta^m\) on independent rollouts. After warm-up, each student update follows five critic updates. For the student update, the teacher and critic predict clean endpoints from the same \(\widetilde z\). Projected DMD~\cite{wang2026pdmd} removes the component of their difference parallel to the critic's residual relative to \(y^m\). The projection is computed separately for video and audio, treating the two stereo channels jointly.

\paragraph{Scoring long rollouts across instruction changes.}
Distillation starts with clips of up to nine chunks. Once the rollout exceeds the teacher's clip duration, the student keeps the same eight-chunk attention window and updates the positions of the active instruction according to Eq.~\eqref{eq:gwm-event-position}. The teacher and critic can still score a short span of the rollout, provided that the instruction applies throughout that span.

\begin{figure}[t]
\centering
\includegraphics[width=\linewidth]{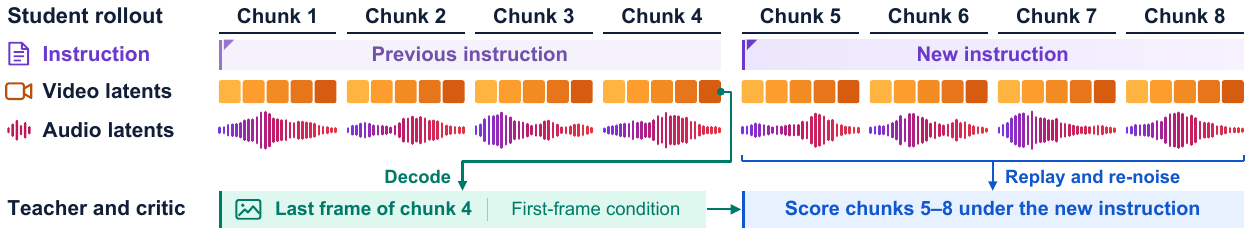}
\caption{\textbf{Scoring an event after an instruction change.} The new instruction takes effect at chunk~5. The teacher and critic score chunks~5--8 using the last frame of chunk~4 as the first-frame condition.}
\label{fig:gwm-event-scoring}
\end{figure}

In the example from Stage~3, suppose the performer is asked to turn toward the camera at chunk~5 (Figure~\ref{fig:gwm-event-scoring}). The new instruction applies to chunks~5--8, but it says nothing about the performer's pose when the turn begins. That pose is visible in the last frame of chunk~4. The teacher and critic can use this frame to judge the turn without applying the new instruction to the preceding action.

For each multi-event rollout, the teacher and critic score one segment sampled uniformly from the eligible segments. The opening segment keeps its original prompt and first frame. For a later segment, the student decodes the last frame it generated before the instruction changed. Both scorers receive this frame together with the new instruction. Section~\ref{sec:ablation-interleaved} compares this approach with scoring later segments from the instruction alone.

For continuous editing under a single instruction, the scoring span covers up to nine consecutive chunks with their aligned source frames. In both cases the student retains its own audiovisual history, and only the noisy targets in the selected span contribute to the loss.

%% file: sections/4_exp.tex
\section{Experiments}
\subsection{Evaluation Setup}

\paragraph{\textbf{Benchmarks.}}
We evaluate \modelname{} on six benchmarks covering five tasks.
For \emph{live video editing}, OpenVE-Bench~\citep{eval_openve} measures instruction adherence and preservation of unedited content.
For \emph{reference-guided editing}, RefVIE-Bench~\citep{eval_kiwi} measures how well a reference subject or background is integrated into a source video.
For \emph{proxy video rendering}, we evaluate on WorldDraft~\citep{eval_worlddraft} and the generalization split of SolarRenderer~\citep{fang2026solarrenderer}. WorldDraft varies scene-description granularity and appearance conditioning. SolarRenderer tests adherence to the motion and structure of a proxy video while preserving reference-frame appearance.
For \emph{image-and-text-conditioned audiovisual generation}, Physics-IQ Verified~\citep{eval_physiq} tests physical outcome prediction from an initial frame and text. Only the visual output is scored.
For \emph{streaming text-to-audiovisual generation}, we evaluate \modelname{} on the Interactive track of StreamAV-Bench~\citep{eval_streamav}. We score 11 interactive dimensions across 160 continuous three-minute streams containing 800 mid-stream updates.

\paragraph{\textbf{Models.}}
Table~\ref{tab:eval-models} lists six general-purpose models for both editing tasks, proxy video rendering, and image-and-text-conditioned audiovisual generation. The nine specialists include four editors, three proxy renderers, and two causal streaming AV generators for StreamAV-Bench, TaoMate-HD-preview~\citep{eval_taomate_hd} and TaoMate-H3 (3-Step LoRA)~\citep{eval_taomate_h3}. In benchmarks, \modelname{} uses eight steps for the first chunk and four per chunk in steady state with agent-driven prompt adaptation (Appendix~\ref{app:eval-protocol}).

\begin{table}[t]
\centering
\caption{Model families and task scope. AV denotes audiovisual generation.}
\label{tab:eval-models}
\smallskip
\small
\setlength{\tabcolsep}{4pt}
\renewcommand{\arraystretch}{1.12}
\begin{tabular*}{\linewidth}{@{\extracolsep{\fill}}p{.267\linewidth}p{.445\linewidth}>{\RaggedRight\arraybackslash}p{.24\linewidth}@{}}
\toprule
\textbf{Model family} & \textbf{Models} & \textbf{Task scope}\\
\midrule
\multicolumn{3}{@{}l}{\textit{General-purpose models (6)}}\\
Commercial systems & Wan~3.0~\citep{eval_wan}, Seedance~2.5~\citep{eval_seedance} & All except Text-to-AV\newline generation (streaming)\\
\addlinespace[2pt]
Bidirectional omni AV & MiniMax-H3-33B~\citep{H3}\newline Pika-H3-33B~\citep{eval_pika}\newline LynnReal-Omni~2.0~\citep{mao2026lynnreal} & All except Text-to-AV\newline generation (streaming)\\
\addlinespace[2pt]
Bidirectional omni video & OmniWeaving-8.3B~\citep{omniweaving2026} & All except Text-to-AV\newline generation (streaming)\\
\midrule
\multicolumn{3}{@{}l}{\textit{Specialist models (9)}}\\
Causal streaming\newline video editors & JoyAI-Video-Edit-16B~\citep{xiao2026joyai}\newline Vidu S3 Editing Pro + Director~\citep{zhang2026vidu} & Live video editing,\newline reference-guided editing\\
\addlinespace[2pt]
Bidirectional video editors & Bernini-R-14B~\citep{eval_bernini}\newline Wan2.1-VACE-14B~\citep{jiang2025vace} & Live video editing,\newline reference-guided editing\\
\addlinespace[2pt]
Causal streaming\newline proxy renderers & SolarRenderer-33B~\citep{fang2026solarrenderer}\newline StreamRender-H3-33B~\citep{streamrenderh3_2026}\newline CWM~2.0~\citep{wang2026code} & Proxy video rendering\\
\addlinespace[2pt]
 Causal streaming\newline AV generators & TaoMate-HD-preview~\citep{eval_taomate_hd}\newline TaoMate-H3 (3-Step LoRA)~\citep{eval_taomate_h3} & Text-to-AV generation (streaming)\\
\midrule
\textbf{Agent-driven causal\newline streaming omni AV} & \modelname{} \textbf{(ours)} & \textbf{All five tasks}\\
\bottomrule
\end{tabular*}
\end{table}

\subsection{Main Results}
\label{sec:gwm-main-results}
With a single causal streaming Omni renderer guided by the Omni Planner, \modelname{} consistently outperforms its bidirectional base model across all five shared benchmarks. 

Under real-time causal constraints, \modelname{} scores 3.66 on OpenVE-Bench and ranks first among the evaluated open-source models on Physics-IQ Verified. On proxy video rendering and reference-guided editing, it further outperforms both Seedance~2.5 and Wan~3.0, ranking first on WorldDraft, SolarRenderer-Bench and RefVIE-Bench. On the Interactive track of StreamAV-Bench, \modelname{} follows visual and audio updates more accurately than causal streaming AV baselines, while achieving lower response latency.  These results show the generative omni abilities and versatility of \modelname{} across diverse tasks.

\paragraph{\textbf{OpenVE-Bench.}}
\modelname{} ranks first among open-source models and third overall with a score of 3.66. It outperforms the bidirectional Omni model LynnReal-Omni~2.0 Flash and the streaming editor JoyAI-Video-Edit-16B by 0.40 and 0.06 points, respectively. 
\modelname{} scores 3.97 on background changes and 3.24 on local additions, compared with 3.74 and 3.30 for Seedance~2.5, respectively.
These results highlight the versatility of \modelname{} across diverse editing tasks, with strong instruction adherence and consistent preservation of unedited content, both essential for live video editing.

\begin{table}[t]
  \centering
  \caption{Quantitative comparison of commercial systems, bidirectional omni models, bidirectional video editors, causal streaming video editors and our agentic causal streaming omni model on OpenVE-Bench~\citep{eval_openve}. \textbf{Bold:} best among all models; \underline{underlining:} best among all open-source models.}
  \label{tab:gwm-openve}
  \begingroup
  \small
  \setlength{\tabcolsep}{3.0pt}
  \renewcommand{\arraystretch}{1.12}
  \newcommand{\gwmGroup}[1]{\rowcolor[HTML]{EFF3F8}[0pt][\tabcolsep]\multicolumn{7}{@{}l@{}}{\hspace{3pt}\textcolor[HTML]{304C67}{\itshape #1}}\\}
  \newcommand{\gwmHead}[2]{%
    \begin{tabular}[c]{@{}c@{}}\textbf{#1}\\\textbf{#2}\end{tabular}%
  }
  \begin{tabular*}{\linewidth}{@{\extracolsep{\fill}}lcccccc@{}}
    \toprule
    \textbf{Model}
      & \gwmHead{Global}{Style}
      & \gwmHead{Local}{Change}
      & \gwmHead{Background}{Change}
      & \gwmHead{Local}{Remove}
      & \gwmHead{Local}{Add}
      & \textbf{Overall} \\
    \midrule
    \gwmGroup{Commercial systems}
    Wan~3.0~\citep{eval_wan} & \textbf{4.76} & \textbf{4.81} & 3.93 & 3.78 & \textbf{3.81} & \textbf{4.22} \\
    Seedance~2.5~\citep{eval_seedance} & 4.31 & 4.21 & 3.74 & 3.50 & 3.30 & 3.81 \\
    \gwmGroup{Bidirectional omni audiovisual models}
    MiniMax-H3-33B~\citep{H3} & 2.11 & 4.57 & \underline{\textbf{4.04}} & \underline{\textbf{4.02}} & \underline{3.34} & 3.62 \\
    Pika-H3-33B~\citep{eval_pika} & 1.74 & \underline{4.58} & 3.86 & 3.70 & 3.11 & 3.40 \\
    LynnReal-Omni~2.0 Flash~\citep{mao2026lynnreal} & 3.56 & 4.27 & 3.61 & 2.01 & 2.87 & 3.26 \\
    \gwmGroup{Bidirectional omni video models}
    OmniWeaving-8.3B~\citep{omniweaving2026} & \underline{4.37} & 3.50 & 2.51 & 2.54 & 2.28 & 3.04 \\
    \gwmGroup{Causal streaming video editors}
    JoyAI-Video-Edit-16B~\citep{xiao2026joyai} & 4.03 & 4.24 & 3.10 & 3.70 & 2.92 & 3.60 \\
    Vidu S3 Editing Pro + Director~\citep{zhang2026vidu} & 1.97 & 3.45 & 1.86 & 1.38 & 2.21 & 2.17 \\
    \gwmGroup{Bidirectional video editors}
    Bernini-R-14B~\citep{eval_bernini} & 2.94 & 2.99 & 2.89 & 2.90 & 2.59 & 2.86 \\
    Wan2.1-VACE-14B~\citep{jiang2025vace} & 1.64 & 1.29 & 1.14 & 1.03 & 1.06 & 1.23 \\
    \midrule
    \rlap{\textcolor[HTML]{E1F4EE}{\rule[-.38em]{\linewidth}{1.22em}}}\modelname{} \textbf{(ours)} & 4.34 & 4.42 & 3.97 & 2.34 & 3.24 & \underline{3.66} \\
    \bottomrule
  \end{tabular*}
  \endgroup
\end{table}

\paragraph{\textbf{RefVIE-Bench.}}
\modelname{} achieves an overall score of 4.68 on RefVIE-Bench (Table~\ref{tab:gwm-refvie}), ranking first overall.
It surpasses LynnReal-Omni~2.0 Flash (4.32) and Bernini-R-14B (4.31).
For background-guided editing, it surpasses Seedance~2.5 in average score (4.24 vs.\ 3.78) and achieves the highest video quality score (3.75) among all evaluated models.
It also leads all evaluated models in reference similarity (4.75) and matting quality (4.23), demonstrating the ability of \modelname{} to faithfully transfer subject identity and visual attributes from reference images while maintaining visual consistency with the source video.

\begin{table}[t]
  \centering
  \caption{Quantitative comparison of commercial systems, bidirectional omni models, bidirectional video editors, causal streaming video editors and our agentic causal streaming omni model for reference-guided video editing on RefVIE-Bench~\citep{eval_kiwi}. \textbf{Bold:} best among all models; \underline{underlining:} best among all open-source models.}
  \label{tab:gwm-refvie}
  \begingroup
  \small
  \setlength{\tabcolsep}{1.7pt}
  \renewcommand{\arraystretch}{1.12}
  \newcommand{\gwmGroup}[1]{\rowcolor[HTML]{EFF3F8}[0pt][\tabcolsep]\multicolumn{10}{@{}l@{}}{\hspace{3pt}\textcolor[HTML]{304C67}{\itshape #1}}\\}
  \newcommand{\gwmHead}[2]{%
    \begin{tabular}[c]{@{}c@{}}\textbf{#1}\\\textbf{#2}\end{tabular}%
  }
  \begin{tabular*}{\linewidth}{@{\extracolsep{\fill}}lccccccccc@{}}
    \toprule
    \textbf{Model}
      & \gwmHead{Identity}{Consist.}
      & \gwmHead{Temporal}{Consist.}
      & \gwmHead{Physical}{Consist.}
      & \gwmHead{Subj.}{Avg.}
      & \gwmHead{Refer.}{Sim.}
      & \gwmHead{Matting}{Quality}
      & \gwmHead{Video}{Quality}
      & \gwmHead{BG}{Avg.}
      & \textbf{Overall} \\
    \midrule
    \gwmGroup{Commercial systems}
    Wan~3.0~\citep{eval_wan} & 4.84 & 4.79 & 4.76 & 4.80 & 4.65 & 4.08 & 3.53 & 4.08 & 4.56 \\
    Seedance~2.5~\citep{eval_seedance} & \textbf{4.98} & \textbf{4.91} & 4.84 & \textbf{4.91} & 4.35 & 3.80 & 3.18 & 3.78 & 4.53 \\
    \gwmGroup{Bidirectional omni audiovisual models}
    MiniMax-H3-33B~\citep{H3} & 4.86 & 4.84 & 4.83 & 4.84 & 4.53 & 3.75 & 3.13 & 3.80 & 4.49 \\
    Pika-H3-33B~\citep{eval_pika} & 4.86 & 4.78 & 4.76 & 4.80 & 4.20 & 3.48 & 2.93 & 3.53 & 4.38 \\
    LynnReal-Omni~2.0 Flash~\citep{mao2026lynnreal} & 4.68 & 4.60 & 4.59 & 4.62 & 4.28 & 3.63 & 3.28 & 3.73 & 4.32 \\
    \gwmGroup{Bidirectional omni video models}
    OmniWeaving-8.3B~\citep{omniweaving2026} & 3.21 & 2.84 & 2.65 & 2.90 & 3.45 & 2.58 & 2.35 & 2.79 & 2.86 \\
    \gwmGroup{Causal streaming video editors}
    JoyAI-Video-Edit-16B~\citep{xiao2026joyai} & 4.31 & 4.15 & 4.03 & 4.16 & 3.68 & 2.98 & 2.65 & 3.10 & 3.81 \\
    Vidu S3 Editing Pro + Director~\citep{zhang2026vidu} & 4.35 & 4.25 & 4.18 & 4.26 & 4.53 & 3.95 & 3.35 & 3.94 & 4.15 \\
    \gwmGroup{Bidirectional video editors}
    Bernini-R-14B~\citep{eval_bernini} & 4.79 & 4.63 & 4.65 & 4.69 & 4.28 & 3.58 & 2.80 & 3.55 & 4.31 \\
    Wan2.1-VACE-14B~\citep{jiang2025vace} & 2.08 & 2.01 & 1.98 & 2.02 & 1.70 & 1.58 & 1.48 & 1.58 & 1.88 \\
    \midrule
    \rlap{\textcolor[HTML]{E1F4EE}{\rule[-.38em]{\linewidth}{1.22em}}}\modelname{} \textbf{(ours)} & \underline{4.91} & \underline{4.90} & \underline{\textbf{4.90}} & \underline{4.90} & \underline{\textbf{4.75}} & \underline{\textbf{4.23}} & \underline{\textbf{3.75}} & \underline{\textbf{4.24}} & \underline{\textbf{4.68}} \\
    \bottomrule
  \end{tabular*}
  \par
  \endgroup
\end{table}

\paragraph{\textbf{WorldDraft.}}
\modelname{} ranks first among all ten evaluated models with an overall score of 67.44 (Table~\ref{tab:gwm-worlddraft}), outperforming Seedance~2.5 and Wan~3.0 by 2.71 and 4.08 points, respectively.
It surpasses both Seedance~2.5 and the specialist renderer SolarRenderer-33B on all four criteria.
In world preservation, \modelname{} outperforms LynnReal-Omni~2.0 Omni-Base by 13.27 points (66.02 vs.\ 52.75), demonstrating stronger adherence to prescribed object motion and camera trajectories.
Compared with SolarRenderer-33B, it further improves visual realization and persistence by 8.43 and 9.62 points, respectively.
These gains show that our Omni Streaming Renderer follows the dynamics specified by the proxy while maintaining the appearance described in the text instruction over time.

\begin{table}[t]
  \centering
  \caption{Quantitative comparison of commercial systems, bidirectional omni models, causal streaming proxy renderers and our agentic causal streaming omni model on WorldDraft~\citep{eval_worlddraft}. \textbf{Bold:} best among all models; \underline{underlining:} best among all open-source models.}
  \label{tab:gwm-worlddraft}
  \begingroup
  \small
  \setlength{\tabcolsep}{1.9pt}
  \renewcommand{\arraystretch}{1.2}
  \newcommand{\gwmGroup}[1]{\rowcolor[HTML]{EFF3F8}[0pt][\tabcolsep]\multicolumn{6}{@{}l@{}}{\hspace{3pt}\textcolor[HTML]{304C67}{\itshape #1}}\\}
  \begin{tabular*}{\linewidth}{@{\extracolsep{\fill}}lccccc@{}}
    \toprule
    \textbf{Model} & \textbf{Preservation} & \textbf{Realization} & \textbf{Quality} & \textbf{Persistence} & \textbf{Overall} \\
    \midrule
    \gwmGroup{Commercial systems}
    Wan~3.0~\citep{eval_wan} & 44.37 & 80.40 & \textbf{66.92} & 75.41 & 63.36 \\
    Seedance~2.5~\citep{eval_seedance} & 58.66 & 75.55 & 63.10 & 69.20 & 64.73 \\
    \gwmGroup{Bidirectional omni audiovisual models}
    MiniMax-H3-33B~\citep{H3} & 50.70 & 76.38 & 64.06 & 70.32 & 63.63 \\
    Pika-H3-33B~\citep{eval_pika} & 65.08 & 75.72 & 62.47 & 68.80 & 65.20 \\
    LynnReal-Omni~2.0 Omni-Base~\citep{mao2026lynnreal} & 52.75 & \underline{\textbf{82.64}} & 61.90 & \underline{\textbf{78.44}} & 66.81 \\
    \gwmGroup{Bidirectional omni video models}
    OmniWeaving-8.3B~\citep{omniweaving2026} & 61.61 & 66.37 & 62.02 & 58.01 & 57.62 \\
    \gwmGroup{Causal streaming proxy renderers}
    SolarRenderer-33B~\citep{fang2026solarrenderer} & 63.28 & 69.97 & 62.48 & 61.68 & 62.59 \\
    StreamRender-H3-33B~\citep{streamrenderh3_2026} & 57.38 & 61.38 & 58.32 & 49.82 & 56.93 \\
    CWM 2.0~\citep{wang2026code} & \underline{\textbf{66.38}} & 67.70 & 61.10 & 57.72 & 59.64 \\
    \midrule
    \rlap{\textcolor[HTML]{E1F4EE}{\rule[-.38em]{\linewidth}{1.22em}}}\modelname{} \textbf{(ours)} & 66.02 & 78.40 & \underline{66.21} & 71.30 & \underline{\textbf{67.44}} \\
    \bottomrule
  \end{tabular*}
  \par\vspace{2pt}
  \endgroup
\end{table}

\paragraph{\textbf{SolarRenderer-Bench.}}
On the generalization split of SolarRenderer-Bench (Table~\ref{tab:gwm-solarrenderer}), \modelname{} ranks first with an overall Elo rating of 1359.69, ahead of MiniMax-H3-33B (1346.27), Wan~3.0 (1333.08), and Seedance~2.5 (1329.92).
In visual quality, it surpasses Seedance~2.5 and Wan~3.0 by 32.67 and 15.16 Elo points, respectively.
Compared with the specialist renderer SolarRenderer-33B, \modelname{} achieves gains of 195.53 Elo points in visual quality and 192.87 in first-frame fidelity.
Together with the WorldDraft results, these findings demonstrate that the agent-guided causal Omni Streaming Renderer in \modelname{} can outperform dedicated renderers and rival leading commercial systems across diverse proxy representations and varying degrees of appearance alignment.

\begin{table}[t]
  \centering
  \caption{Quantitative comparison of commercial systems, bidirectional omni models, causal streaming proxy renderers and our agentic causal streaming omni model on SolarRenderer-Bench~\citep{fang2026solarrenderer} (generalization split). \textbf{Bold:} best among all models; \underline{underlining:} best among all open-source models.}
 \label{tab:gwm-solarrenderer}
  \begingroup
  \small
  \setlength{\tabcolsep}{3.2pt}
  \renewcommand{\arraystretch}{1.12}
  \newcommand{\gwmGroup}[1]{\rowcolor[HTML]{EFF3F8}[0pt][\tabcolsep]\multicolumn{6}{@{}l@{}}{\hspace{3pt}\textcolor[HTML]{304C67}{\itshape #1}}\\}
  \begin{tabular*}{\linewidth}{@{\extracolsep{\fill}}lccccc@{}}
    \toprule
    \textbf{Model} & \textbf{Quality} & \textbf{Structure} & \textbf{First frame} & \textbf{Auto.} & \textbf{Overall} \\
    \midrule
    \gwmGroup{Commercial systems}
    Wan~3.0~\citep{eval_wan} & 1314.05 & \textbf{1197.87} & 1311.83 & 70.41 & 1333.08 \\
    Seedance~2.5~\citep{eval_seedance} & 1296.54 & 1152.03 & 1327.76 & 69.43 & 1329.92 \\
    \gwmGroup{Bidirectional omni audiovisual models}
    MiniMax-H3-33B~\citep{H3} & \underline{\textbf{1345.87}} & 1157.72 & 1325.14 & 70.57 & 1346.27 \\
    Pika-H3-33B~\citep{eval_pika} & 1265.37 & 1119.37 & 1258.20 & 69.38 & 1272.70 \\
    LynnReal-Omni~2.0 Flash~\citep{mao2026lynnreal} & 1200.94 & 1040.44 & 1189.01 & 69.71 & 1200.10 \\
    \gwmGroup{Bidirectional omni video models}
    OmniWeaving-8.3B~\citep{omniweaving2026} & 468.79 & 748.37 & 453.29 & 62.66 & 464.25 \\
    \gwmGroup{Causal streaming proxy renderers}
    SolarRenderer-33B~\citep{fang2026solarrenderer} & 1133.68 & \underline{1162.83} & 1154.02 & 70.73 & 1156.93 \\
    StreamRender-H3-33B~\citep{streamrenderh3_2026} & 397.93 & 710.57 & 382.43 & 62.99 & 464.25 \\
    CWM 2.0~\citep{wang2026code} & 1021.86 & 1117.58 & 1042.97 & \underline{\textbf{70.92}} & 1045.31 \\
    \midrule
    \rlap{\textcolor[HTML]{E1F4EE}{\rule[-.38em]{\linewidth}{1.22em}}}\modelname{} \textbf{(ours)} & 1329.21 & 1095.68 & \underline{\textbf{1346.89}} & 69.64 & \underline{\textbf{1359.69}} \\
    \bottomrule
  \end{tabular*}
  \par
  \endgroup
\end{table}

\paragraph{\textbf{Physics-IQ Verified.}}
Given only an initial frame and a text instruction, \modelname{} achieves a score of \(39.58 \pm 0.29\) over four runs, ranking first among open-source models and second overall (Table~\ref{tab:gwm-physics-iq}).
It outperforms the bidirectional Omni models MiniMax-H3-33B and Pika-H3-33B by 4.96 and 4.73 points, respectively.
These results demonstrate that the capabilities of \modelname{} extend beyond video editing and proxy video rendering to physically accurate video generation.

\begin{table}[t]
  \centering
  \caption{Quantitative comparison of commercial systems, bidirectional omni models and our agentic causal streaming omni model on Physics-IQ~Verified~\citep{eval_physiq}. \textbf{Bold:} best among all models; \underline{underlining:} best among all open-source models.}
  \label{tab:gwm-physics-iq}
  \begingroup
  \small
  \setlength{\tabcolsep}{1.65pt}
  \renewcommand{\arraystretch}{1.12}
  \newcommand{\gwmGroup}[1]{\rowcolor[HTML]{EFF3F8}[0pt][\tabcolsep]\multicolumn{6}{@{}l@{}}{\hspace{3pt}\textcolor[HTML]{304C67}{\itshape #1}}\\}
  \begin{tabular*}{\linewidth}{@{\extracolsep{\fill}}lccccc@{}}
    \toprule
    \textbf{Model} & \textbf{SP} & \textbf{ST} & \textbf{WS} & \textbf{MSE score} & \textbf{Verified} \\
    \midrule
    \gwmGroup{Commercial systems}
    Wan~3.0~\citep{eval_wan} & 42.90\,\(\pm\)\,1.11 & 19.47\,\(\pm\)\,1.22 & 27.16\,\(\pm\)\,0.96 & 19.48\,\(\pm\)\,1.37 & 27.25\,\(\pm\)\,1.07 \\
    Seedance~2.5~\citep{eval_seedance} & \textbf{56.84}\,\(\pm\)\,1.29 & 29.33\,\(\pm\)\,1.21 & 41.92\,\(\pm\)\,1.08 & \textbf{31.61}\,\(\pm\)\,0.35 & \textbf{39.93}\,\(\pm\)\,0.81 \\
    \gwmGroup{Bidirectional omni audiovisual models}
    MiniMax-H3-33B~\citep{H3} & 52.21\,\(\pm\)\,0.77 & 22.31\,\(\pm\)\,1.40 & 35.52\,\(\pm\)\,0.54 & 28.42\,\(\pm\)\,0.77 & 34.62\,\(\pm\)\,0.58 \\
    Pika-H3-33B~\citep{eval_pika} & 53.77\,\(\pm\)\,0.92 & 20.66\,\(\pm\)\,0.49 & 36.65\,\(\pm\)\,0.69 & 28.32\,\(\pm\)\,0.45 & 34.85\,\(\pm\)\,0.51 \\
    LynnReal-Omni~2.0 Flash~\citep{mao2026lynnreal} & 44.05\,\(\pm\)\,1.29 & \underline{\textbf{34.54}}\,\(\pm\)\,2.42 & 32.75\,\(\pm\)\,1.48 & 28.75\,\(\pm\)\,1.32 & 35.02\,\(\pm\)\,1.60 \\
    \gwmGroup{Bidirectional omni video models}
    OmniWeaving-8.3B~\citep{omniweaving2026} & 41.22\,\(\pm\)\,2.19 & 28.78\,\(\pm\)\,3.31 & 27.51\,\(\pm\)\,2.11 & 25.40\,\(\pm\)\,2.10 & 30.73\,\(\pm\)\,2.27 \\
    \midrule
    \rlap{\textcolor[HTML]{E1F4EE}{\rule[-.38em]{\linewidth}{1.22em}}}\modelname{} \textbf{(ours)} & \underline{56.68}\,\(\pm\)\,0.45 & 29.57\,\(\pm\)\,0.54 & \underline{\textbf{42.09}}\,\(\pm\)\,0.49 & \underline{29.99}\,\(\pm\)\,0.37 & \underline{39.58}\,\(\pm\)\,0.29 \\
    \bottomrule
  \end{tabular*}
  \par
  \endgroup
\end{table}

\paragraph{\textbf{StreamAV-Bench.}}
On the Interactive track, \modelname{} leads on 8 of 11 dimensions, covering update following (VUF, AUF), achievement rate (PVUAR, PAUAR), response latency (PVRL, PARL), visual state retention (VSR), and historical dependency adherence (HDF) (Table~\ref{tab:gwm-streamav}).
Its visual update achievement rate reaches 0.714 (about \(2.5\times\) TaoMate-HD-preview's 0.284), while audio achievement rises to 0.689 vs.\ 0.396 and 0.590; for achieved updates, it responds faster in both video (4.238~s) and audio (2.350~s).
On the remaining three dimensions---update-boundary continuity (PVC, PAC) and audio state retention (ASR)---\modelname{} ranks second, whereas the TaoMate baselines' slight edge coincides with much lower update achievement rates, suggesting more conservative mid-stream updates.
Appendix~\ref{app:eval-protocol} and Table~\ref{tab:appendix-streamav-full} provide the evaluation protocol and metric definitions.

\begin{table}[ht]
  \centering
  \caption{Quantitative comparison of causal streaming audiovisual generators on the Interactive track of StreamAV-Bench~\citep{eval_streamav} (160 three-minute streams, 800 mid-stream updates). \modelname{} uses agent-driven structured conditioning, while both TaoMate baselines use raw prompts. PVRL and PARL are in seconds (for achieved updates); arrows indicate the preferred direction, and \textbf{bold} marks the best score per column (metric definitions in Appendix Table~\ref{tab:appendix-streamav-full}).}
  \label{tab:gwm-streamav}
  \begingroup
  \small
  \renewcommand{\arraystretch}{1.12}
  \setlength{\tabcolsep}{1.5pt}
  \setlength{\aboverulesep}{0.25ex}
  \setlength{\belowrulesep}{0.4ex}
  \newcommand{\gwmHead}[2]{\textbf{#1}\,#2}
  \begin{tabular*}{\linewidth}{@{\extracolsep{\fill}}lccccccccccc@{}}
    \toprule
    \makebox[.245\linewidth][l]{\textbf{Model}} & \gwmHead{VUF}{$\uparrow$} & \gwmHead{AUF}{$\uparrow$} & \gwmHead{PVUAR}{$\uparrow$} & \gwmHead{PAUAR}{$\uparrow$} & \gwmHead{PVRL}{$\downarrow$} & \gwmHead{PARL}{$\downarrow$} & \gwmHead{VSR}{$\uparrow$} & \gwmHead{ASR}{$\uparrow$} & \gwmHead{HDF}{$\uparrow$} & \gwmHead{PVC}{$\uparrow$} & \gwmHead{PAC}{$\uparrow$} \\
    \midrule
    TaoMate-HD-preview~\citep{eval_taomate_hd} & 2.112 & 2.564 & 0.284 & 0.396 & 5.038 & 3.890 & 4.646 & \textbf{4.296} & 4.383 & 4.345 & \textbf{4.720} \\
    TaoMate-H3 (3-Step LoRA)~\citep{eval_taomate_h3} & 2.060 & 3.322 & 0.273 & 0.590 & 7.678 & 4.759 & 4.382 & 2.933 & 4.306 & \textbf{4.950} & 4.536 \\
    \midrule
    \rlap{\textcolor[HTML]{E1F4EE}{\rule[-.38em]{\linewidth}{1.22em}}}\modelname{} \textbf{(ours)} & \textbf{3.791} & \textbf{3.701} & \textbf{0.714} & \textbf{0.689} & \textbf{4.238} & \textbf{2.350} & \textbf{4.664} & 3.904 & \textbf{4.577} & 4.701 & 4.659 \\
    \bottomrule
  \end{tabular*}
  \par
  \endgroup
\end{table}

\subsection{Case Study}
\label{sec:case-study}

\begin{figure}[!p]
  \centering
  \includegraphics[width=\textwidth]{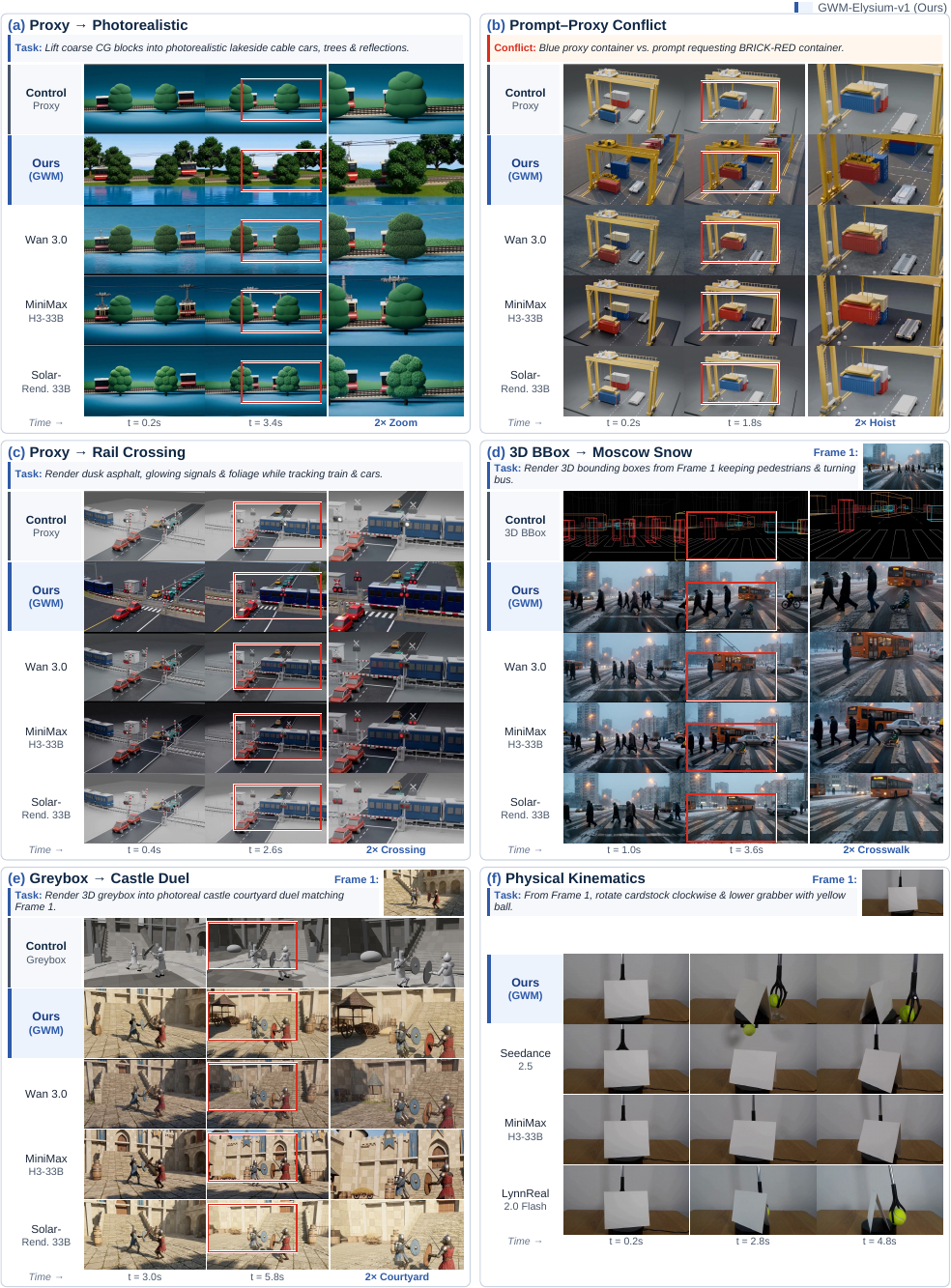}
  \caption{\textbf{Proxy video rendering and physical prediction (Tables~\ref{tab:gwm-worlddraft}--\ref{tab:gwm-physics-iq}).}
  (a--e)~WorldDraft and SolarRenderer-Bench against Wan~3.0, MiniMax-H3-33B, and SolarRenderer-33B; (f)~Physics-IQ Verified against Table~\ref{tab:gwm-physics-iq} omni
  baselines (Seedance~2.5, MiniMax-H3-33B, LynnReal-Omni~2.0 Flash).}
  \label{fig:case-generation-control}
\end{figure}

\begin{figure}[!p]
  \centering
  \includegraphics[width=\textwidth]{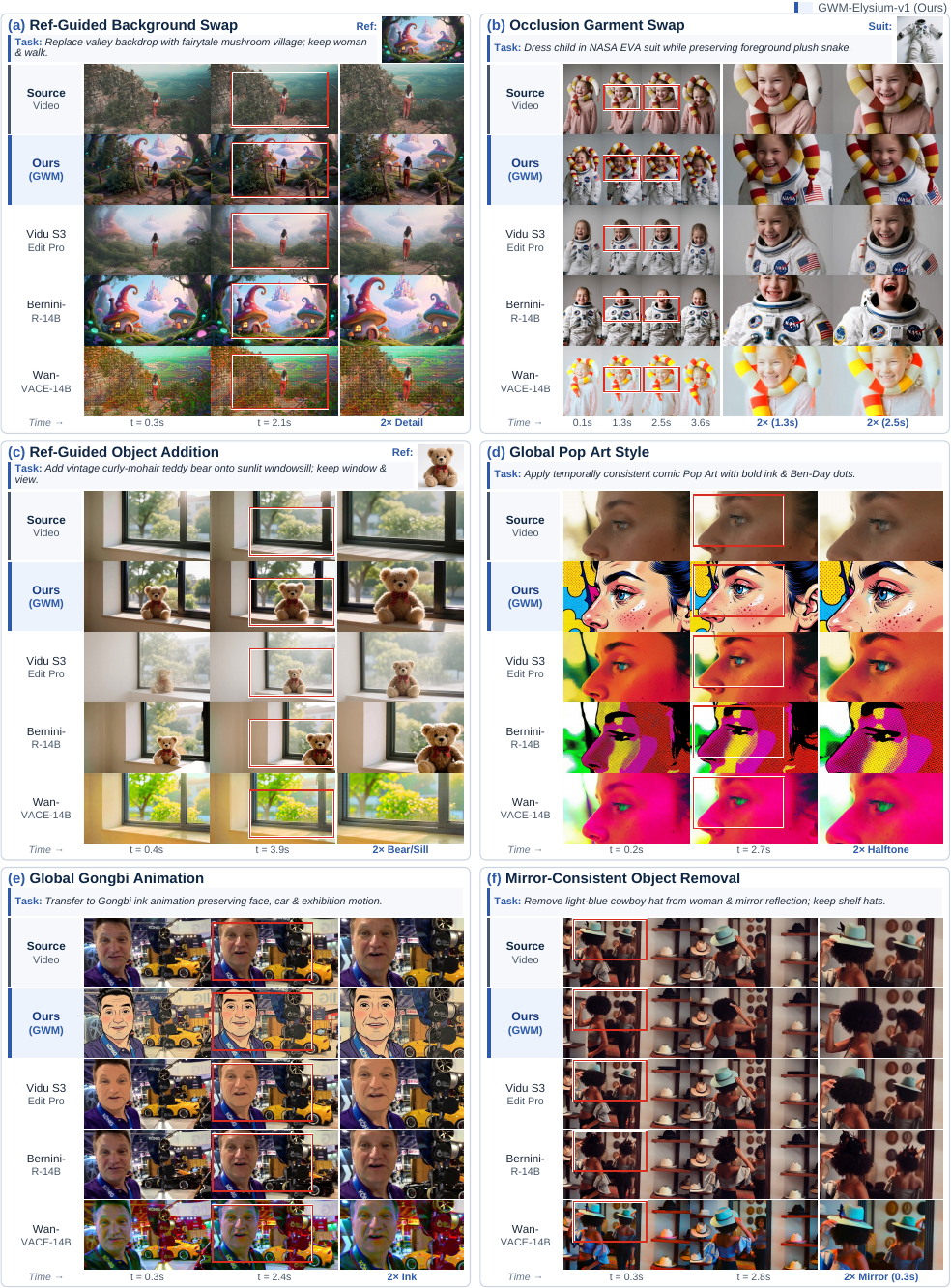}
  \caption{\textbf{Reference-guided and general video editing (Tables~\ref{tab:gwm-openve}--\ref{tab:gwm-refvie}).}
  (a--c)~RefVIE-Bench and (d--f)~OpenVE-Bench against Vidu~S3 Editing Pro, Bernini-R-14B, and Wan2.1-VACE-14B (labeled Wan-VACE-14B in all six panels).}
  \label{fig:case-video-editing}
\end{figure}

Figures~\ref{fig:case-generation-control} and~\ref{fig:case-video-editing} compare \modelname{} against representative baselines from Tables~\ref{tab:gwm-openve}--\ref{tab:gwm-physics-iq} across
all five benchmarks, without task-specific masks or adapters.

\filbreak
\paragraph{\textbf{Proxy video rendering and physical prediction.}}
In Figure~\ref{fig:case-generation-control}, \modelname{} lifts coarse geometric controls into photorealistic, temporally coherent scenes where baselines retain draft-like shading or lose synchronization. On WorldDraft, it renders realistic foliage, water reflections, and crossing signals under occlusion~(a,c) and resolves prompt--proxy conflict by painting the lifted container brick-red rather than leaking the blue proxy~(b). On SolarRenderer-Bench, it reconstructs dense crossing pedestrians and a turning trolleybus from 3D bounding boxes~(d) and lifts an untextured 3D greybox into a sunlit medieval castle duel while preserving the stone arches and courtyard cart~(e), avoiding baseline pedestrian drops, altered castle facades, hallucinated banners, and overexposure. On Physics-IQ Verified~(f), it predicts coupled cardstock rotation and grabber ball release from the initial frame and text instruction, whereas baselines remain nearly static or lag.

\paragraph{\textbf{Reference-guided and general video editing.}}
In Figure~\ref{fig:case-video-editing}, \modelname{} achieves cleaner compliance and background retention across reference-guided and open-ended edits. On RefVIE-Bench, it swaps the valley backdrop while keeping the walking subject sharp~(a), dresses the child in the NASA EVA suit under occlusion without erasing the foreground plush snake~(b), and inserts a sunlit vintage teddy bear onto the windowsill with realistic shadows and stable tracking~(c). On OpenVE-Bench, it sustains Pop Art Ben-Day halftones~(d) and Gongbi ink brushwork~(e) where baselines fall back to flat tints, blotches, or unstylized frames; on mirror-consistent object removal~(f), it erases the cowboy hat simultaneously from both the woman's head and her mirror reflection while preserving shelf hats, whereas baselines leave both hats intact or hallucinate spiky artifacts.

\begin{figure}[b]
  \centering
  \includegraphics[width=0.83\textwidth]{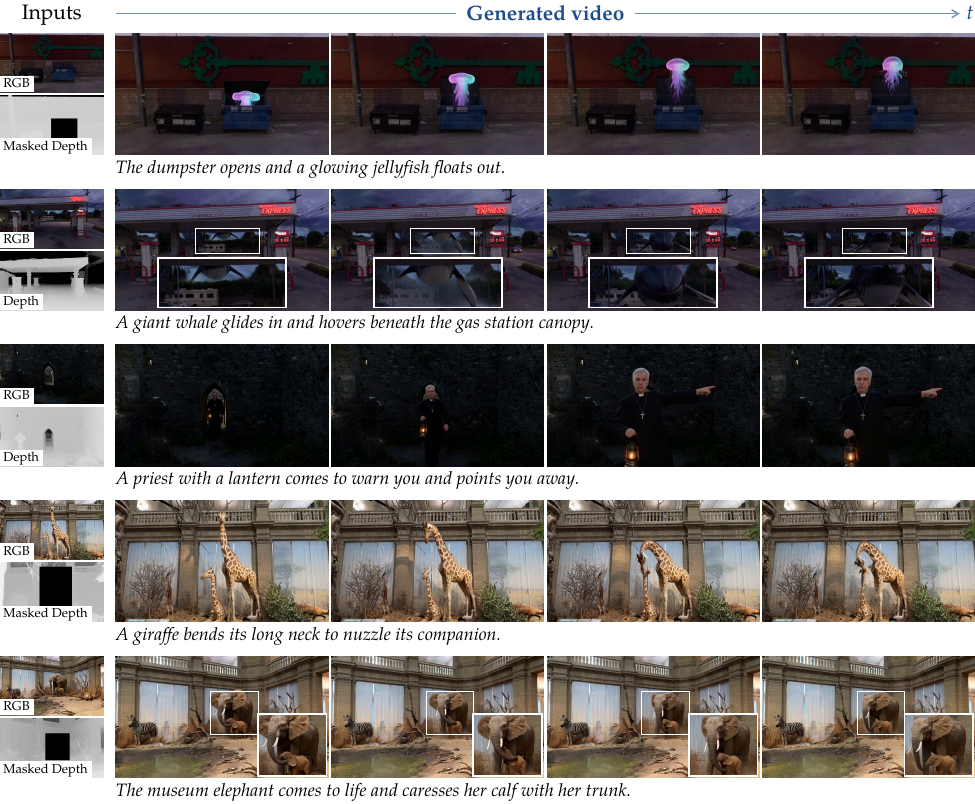}
  \caption{\textbf{Ref2V results.} Left: scene RGB and depth inputs. Right: generated
  frames, evenly spaced in time. White boxes show zoomed-in views.}
  \label{fig:case-ref2v}
\end{figure}

\begin{figure}[tbp]
  \centering
  \includegraphics[width=0.83\textwidth]{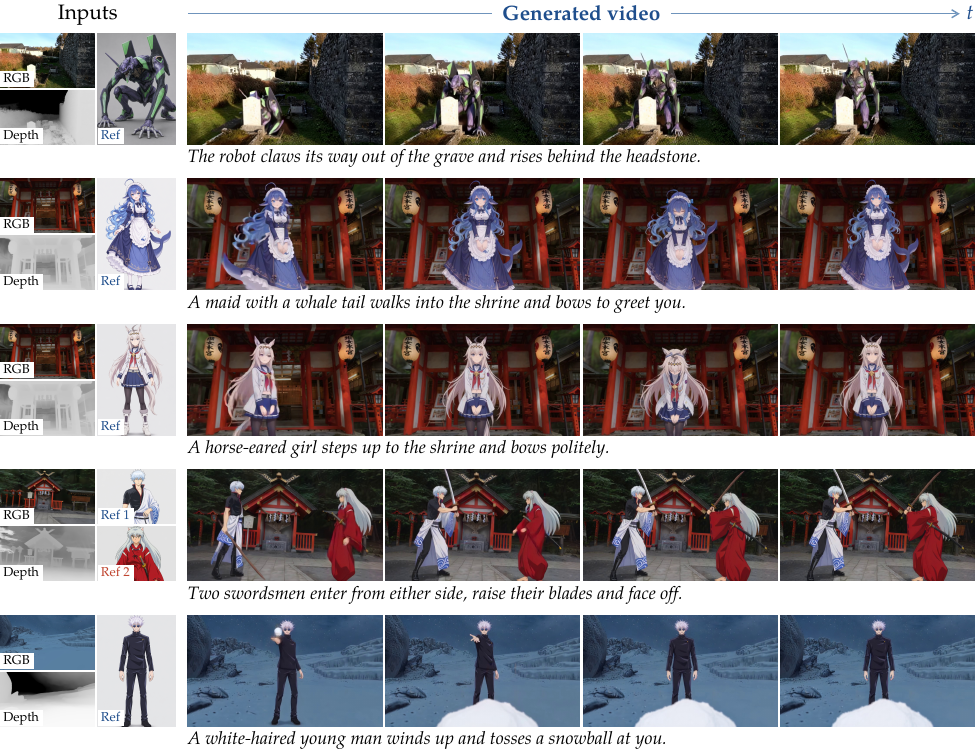}
  \caption{\textbf{Multi-Ref Edit results.} Left: scene RGB, depth, and character
  references. Right: generated frames, evenly spaced in time.}
  \label{fig:case-multiref-edit}
\end{figure}

\paragraph{\textbf{Hybrid 3DGS--video rendering.}}
In the pipeline described in Section~\ref{sec:inf-hybrid-render}, Ref2V uses the RGB image and depth map rendered from a 3DGS scene to generate events such as a whale gliding beneath a gas station canopy (Figure~\ref{fig:case-ref2v}). Multi-Ref Edit additionally uses one or more character references to guide the appearance of each subject (Figure~\ref{fig:case-multiref-edit}).

\begingroup
\titlespacing*{\paragraph}{0pt}{1.6ex plus .4ex minus .2ex}{1em}
\setlength{\textfloatsep}{13pt plus 2pt minus 2pt}
\subsection{Ablation Study}

\begin{table}[t]
\centering
\vspace{-10px}
\caption{\textbf{Audio during four-step distillation.} Full and Step denote full-range and step-interval sampling. Contrastive Language--Audio Pretraining (CLAP) scores compare each soundtrack with the prompt (text) and reference recording (audio). Qwen3-Omni rates tonal noise and hum from 0 (absent) to 2 (strong). The last row gives the 95\% confidence interval (CI) for each difference.}
\label{tab:gwm-scoring-interval}
\small
\setlength{\tabcolsep}{3pt}
\renewcommand{\arraystretch}{1.12}
\begin{tabular*}{\linewidth}{@{\extracolsep{\fill}}lrrrrrrrr@{}}
\toprule
& \multicolumn{2}{c}{\textbf{CLAP (text)} \(\uparrow\)}
& \multicolumn{2}{c}{\textbf{CLAP (audio)} \(\uparrow\)}
& \multicolumn{2}{c}{\textbf{Tonal noise} \(\downarrow\)}
& \multicolumn{2}{c}{\textbf{Hum} \(\downarrow\)}\\
\cmidrule(lr){2-3}\cmidrule(lr){4-5}\cmidrule(lr){6-7}\cmidrule(l){8-9}
Updates & Full & Step & Full & Step & Full & Step & Full & Step\\
\midrule
50  & 0.2345 & 0.2535 & 0.4710 & 0.4991 & 1.750 & 1.703 & 0.547 & 0.516\\
70  & 0.2577 & 0.2754 & 0.4900 & 0.5257 & 1.619 & 1.381 & 0.762 & 0.825\\
90  & 0.2668 & 0.2815 & 0.5134 & 0.5484 & 1.469 & 1.141 & 0.563 & 0.688\\
100 & 0.2624 & 0.2766 & 0.5191 & 0.5455 & 1.391 & 1.266 & 0.594 & 0.906\\
\midrule
\(\Delta_{100}\) & \multicolumn{2}{c}{\(+0.0142\)} & \multicolumn{2}{c}{\(+0.0264\)} & \multicolumn{2}{c}{\(-0.125\)} & \multicolumn{2}{c}{\(+0.313\)}\\
95\% CI & \multicolumn{2}{c}{\footnotesize\([-0.0016,0.0296]\)} & \multicolumn{2}{c}{\footnotesize\([0.0122,0.0408]\)} & \multicolumn{2}{c}{\footnotesize\([-0.359,0.109]\)} & \multicolumn{2}{c}{\footnotesize\([0.063,0.563]\)}\\
\bottomrule
\end{tabular*}
\par\smallskip
\begin{minipage}{\linewidth}
\footnotesize
\(\Delta_{100}\) is Step minus Full at 100 updates. Intervals use 20{,}000 paired bootstrap resamples of prompts stratified by task. Scores use unaveraged student weights. Update counts exclude steps with zero learning rate. One invalid rating at 70 updates leaves 63 matched prompts for both noise measures. All other means use 64 prompts.
\end{minipage}
\end{table} 

\subsubsection{Effect of the Scoring Interval on Audio}
\label{sec:ablation-scoring-interval}

Matching the scoring interval to the denoising step in Stage~4 (Section~\ref{sec:gwm-renderer-training}) improved the average similarity between generated and reference audio at all four checkpoints (Table~\ref{tab:gwm-scoring-interval}). Tonal noise was also lower on average at every checkpoint, while low-frequency hum was higher at the last three.

\paragraph{\textbf{Comparison.}}
We trained two students on the same sequence of tasks during short-rollout distillation. Both used projected DMD and the same four denoising steps. In the \emph{full-range} run, the scoring time \(s\) was drawn uniformly over the range \(0.02<\sigma_v(s)<0.98\), independently of the replay step \(h\). The \emph{step-interval} run further restricted \(s\) to \((u_{h+1},u_h)\). Both runs predate the increase in the upper bound on \(\sigma_v\) to \(0.99\) in Eq.~\eqref{eq:gwm-score}. Each rule applied from critic warm-up onward, changing both the overall distribution of \(s\) and its dependence on \(h\).

The evaluation covered the same 64 audiovisual prompts at each checkpoint, with 16 prompts per task across text-to-audiovisual generation, first-frame-conditioned generation, multi-reference generation and multi-reference editing. Contrastive Language--Audio Pretraining (CLAP)~\citep{wu2022clap} maps text and audio to a shared embedding space. For each generated soundtrack, we measured cosine similarity to the sound description in the prompt and to the reference recording. Qwen3-Omni~\citep{xu2025qwen3omni} rated sustained tones such as ringing or whistling separately from low-frequency hum, each on a scale from 0 (absent) to 2 (strong).

Step-interval sampling gave a closer match to the reference recording on 41 to 45 of the 64 prompts at each checkpoint. After 100 updates, the mean gain in reference similarity was \(0.0264\). The gain in audio--text similarity was smaller (\(0.0142\)), and its confidence interval included zero.

A closer match to the recording could still come with more background noise. Of the 45 prompts for which reference similarity improved at 100 updates, Qwen3-Omni rated low-frequency hum as stronger on 14, weaker on eight and unchanged on 23.

\subsubsection{Interleaved Distillation}
\label{sec:ablation-interleaved}

The undistilled \textbf{Teacher Forcing} baseline uses 50 denoising steps. Distribution matching distillation (DMD) produced three four-step students from this checkpoint. We evaluated all four models on the same 238 multi-turn sessions.

\paragraph{\textbf{Scoring at instruction boundaries.}}
\textbf{Fixed-window scoring} covers eight consecutive chunks and can span an instruction change. \textbf{Segment-aligned scoring} covers one sampled segment under its own instruction (Section~\ref{sec:gwm-renderer-training}). Both segment-aligned variants retain the original first frame for the opening segment. For later segments, one variant gives the teacher and critic only the new instruction. The other also supplies the \emph{pre-switch frame}, the last frame the student generated before the instruction changed.

\paragraph{\textbf{Metrics.}}
All three rates lie in \([0,1]\). The 95\% confidence intervals in Table~\ref{tab:ablation-interleaved} come from a session-level bootstrap.
\begin{itemize}
\item \textbf{Content execution rate (CER).} A large language model receives the instruction, the previous turn's last frame and 16 frames from the current turn. CER is the fraction of action turns in which the judge finds the requested change complete and the final frame in the requested state. Hold turns are excluded.
\item \textbf{Seam break rate (SBR).} SBR is the fraction of turn boundaries with a detected break. On \(64\times64\) grayscale frames, let \(d[c]\) and \(J[c]\) be the mean absolute differences from frame \(c-1\) to frames \(c\) and \(c+1\), respectively. At a boundary \(e\), we test \(c\in[e-1,e+5]\). A break occurs if \(d[c]>1.56\max(d[c-1],d[c+1])\) or \(J[c]>1.56\max(J[c-2],J[c+2])\). The triggering difference must also exceed twice its median over the surrounding \(\pm12\) frames and reach at least 8 gray levels.
\item \textbf{Preservation rate (PVR).} PVR averages the action execution rate and the hold rate. A hold turn is eligible only if the preceding action succeeded. The hold rate is the fraction of eligible turns in which the judge detects no substantial new content.
\end{itemize}

\begin{table}[t]
\centering
\caption{%
  \textbf{Interleaved distillation on 238 sessions.} Teacher Forcing uses 50 steps. The four-step students use distribution matching distillation (DMD). Columns report content execution rate (CER), seam break rate (SBR) and preservation rate (PVR). Brackets give 95\% confidence intervals. Bold marks the best four-step result in each column.
}
\label{tab:ablation-interleaved}
\small
\begin{tabular}{lcccc}
\toprule
Method & Steps & CER\,$\uparrow$ & SBR\,$\downarrow$ & PVR\,$\uparrow$ \\
\midrule
Teacher Forcing          & 50 & 0.56\,{\scriptsize[0.53,0.59]} & 0.029 & 0.54 \\
Fixed-window scoring (eight chunks) & 4 & 0.53\,{\scriptsize[0.50,0.57]} & 0.175 & 0.42 \\
Segment-aligned scoring without the pre-switch frame & 4 & 0.60\,{\scriptsize[0.57,0.63]} & 0.997 & 0.39 \\
\textbf{Segment-aligned scoring with the pre-switch frame (ours)} & 4 & \textbf{0.68}\,{\scriptsize[0.65,0.71]} & \textbf{0.006} & \textbf{0.63} \\
\bottomrule
\end{tabular}
\end{table}

\paragraph{\textbf{Results.}}
A performer can turn toward the camera as instructed even if the turn starts from the wrong pose (Figure~\ref{fig:gwm-event-scoring}). Across the 238 sessions, aligning the scoring window to the instruction raised CER from 0.53~to~0.60 (Table~\ref{tab:ablation-interleaved}). Without the pre-switch frame, however, the seam detector flagged nearly every turn boundary (SBR 0.997, up from 0.175 with fixed-window scoring).

The student retained its own history in both segment-aligned runs. When the teacher and critic also saw the last frame before the switch, SBR fell to 0.006, below the 50-step reference (0.029). CER rose from 0.60 to 0.68 and PVR from 0.39 to 0.63.

Some instructions explicitly call for an abrupt change. On the 170-session core set, we compare peak frame differences in pairs of 2\,s windows. One window straddles a boundary where the user requested an abrupt change. The other lies within a turn that should evolve smoothly. The area under the receiver operating characteristic curve (AUC) is the probability that the first peak exceeds the second (chance 0.5). Segment-aligned scoring with the pre-switch frame improved AUC over fixed-window scoring by \(0.101\) in a paired comparison (95\% confidence interval \([0.042,0.157]\), \(p<0.05\)).

For each turn's final frame, we rank the session's instructions using a model trained with sigmoid loss for language--image pre-training (\mbox{SigLIP-so400m}). Top-1 accuracy for retrieving the turn's own instruction ranged from 0.49 to 0.57 across variants (chance 0.274). No pairwise difference was statistically significant.

\subsection{Streaming Inference Efficiency}
\label{sec:exp-inference}

\paragraph{\textbf{Setup.}}
On two NVIDIA~H200 nodes at \(1344{\times}768\), \modelname{} reaches a median pipeline time \(T\) of \(442.3\text{ ms}\) (Eq.~\eqref{eq:inf-pacing}) with native source encoding and TAEH3 output, giving \(1.60{\times}\) headroom against the \(708.3\text{ ms}\) 24~fps budget and a median client latency \(L\) of \(927.2\text{ ms}\) (from sending the last input frame of a chunk to receiving its decoded output).
Unless noted otherwise, runs benchmark the video path (Section~\ref{sec:streaming-inference}) with eight context chunks, four steady-state denoising steps, audio denoising disabled, selective FP8, block fusion, and AdaLN tables active.
One node uses one host GPU and \(\mathrm{SP}{=}7\) workers; two nodes over \(8{\times}400\text{ Gb/s}\) InfiniBand use two host GPUs and \(\mathrm{SP}{=}14\) workers.

\begin{figure}[htbp]
  \centering
  \includegraphics[width=\textwidth]{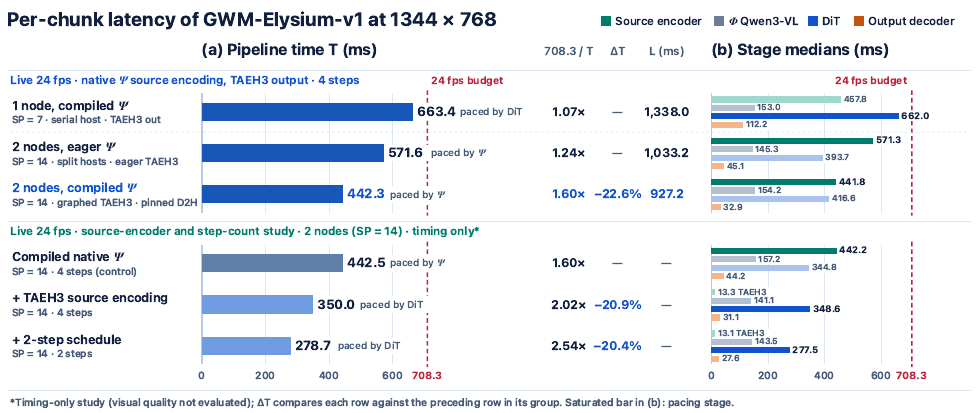}
  \caption{\textbf{Per-chunk video latency of \modelname{} at \(1344{\times}768\) on NVIDIA~H200 GPUs.}
  (a)~Median pipeline time \(T\) (Eq.~\eqref{eq:inf-pacing}) against the \(708.3\text{ ms}\) 24~fps playback budget (red dashed), budget headroom \(708.3/T\), within-group paired \(\Delta T\), and client latency \(L\).
  (b)~Independent stage medians; the saturated bar in each row marks the pacing stage, while output decoding (including D2H transfer) overlaps the next chunk.
  The lower section reports a separate two-node timing study (\(\mathrm{SP}{=}14\), visual quality not evaluated) comparing compiled native \(\Psi\) at four steps against TAEH3 live source encoding at four and two denoising steps.}
  \label{fig:inf-efficiency-suite}
\end{figure}

\paragraph{\textbf{Live streaming.}}
Figure~\ref{fig:inf-efficiency-suite} compares steady-state per-chunk medians at 24~fps.
On one node with compiled \(\Psi\), both encoders and the decoder share one host GPU, and \(T{=}663.4\text{ ms}\) (\(1.07{\times}\)) is paced by the DiT (\(662.0\text{ ms}\)).
On two nodes, the encoders run on separate host GPUs while TAEH3 shares the GPU running \(\Phi\), shifting the bottleneck to source encoding \(\Psi\).
Comparing the two-node configurations, compiling untiled \(\Psi\) together with CUDA-graphed TAEH3 decoding and pinned D2H transfers lowers \(\Psi\) from \(571.3\) to \(441.8\text{ ms}\) (\(-22.7\%\)) and decode-plus-transfer from \(45.1\) to \(32.9\text{ ms}\) (within which D2H drops from \(28.0\) to \(15.2\text{ ms}\)).
Although DiT time rises from \(393.7\) to \(416.6\text{ ms}\), it remains below \(\Psi\), so \(T\) falls by \(22.6\%\) (\(571.6 \to 442.3\text{ ms}\)) and \(L\) falls by \(10.3\%\) (\(1{,}033.2 \to 927.2\text{ ms}\)).

\paragraph{\textbf{Source encoding and step count.}}
The lower section of Figure~\ref{fig:inf-efficiency-suite} reports a separate two-node timing study (\(\mathrm{SP}{=}14\), visual quality not evaluated) that varies the live source encoder and step count while keeping reference images on \(\Psi\).
With compiled native \(\Psi\), reducing denoising from four steps to two lowers DiT time (\(344.8 \to 241.8\text{ ms}\)) while leaving pipeline time nearly unchanged (\(442.5\) vs.\ \(443.8\text{ ms}\)) because \(\Psi\) paces the pipeline.
At four steps, replacing \(\Psi\) with the TAEH3 encoder cuts source encoding to \(13.3\text{ ms}\) with comparable DiT time (\(344.8\) vs.\ \(348.6\text{ ms}\)), lowering \(T\) by \(20.9\%\) to \(350.0\text{ ms}\) (\(2.02{\times}\)).
With TAEH3 source encoding, two-step sampling reduces \(T\) by a further \(20.4\%\) to \(278.7\text{ ms}\) (\(2.54{\times}\)).

\paragraph{\textbf{Offline decoding and output agreement.}}
For a 158-frame offline edit, native causal 3D VAE decoding takes a median \(746.1\text{ ms}\) per chunk on one node and \(609.4\text{ ms}\) on two, with total clip wall times of \(12.64\) and \(9.93\text{ s}\), respectively; decoding with TAEH3 on two nodes reduces total wall time to \(5.82\text{ s}\).
Against native decoding, graphed TAEH3 output achieves \(31.28\text{ dB}\) PSNR; in a closed-loop comparison between the eager and optimized two-node configurations, outputs agree at \(27.95\text{ dB}\) PSNR and \(0.904\) SSIM~\citep{wang2004image}.

\begin{table}[t]
\centering
\caption{\textbf{Host contention and interactive session operations on H200 GPUs} (ms, audio denoising disabled).
Each contention row compares concurrent GPU sharing against its own isolated reference without the listed concurrent stage (ratio \(=\) concurrent/reference).
Session rows run at \(\mathrm{SP}{=}14\): session-ready times measure cached aspect-ratio switching before the first frame; four-reference application includes both encoders and the 50-layer global KV refresh (history cleared, queueing excluded); event suffix prefill covers streams without a source video (Table~\ref{tab:gwm-reference-tasks}; \({\approx}45\text{ ms}\) in \(\Phi\), \(15\text{ ms}\) in the DiT).}
\label{tab:inf-interaction}
\small
\begin{tabular*}{\linewidth}{@{\extracolsep{\fill}}llrrr@{}}
  \toprule
  Timed stage & Concurrent workload & Concurrent & Reference & Ratio \\
  \midrule
  \(\Phi\), single host & Native \(\Psi\) & 572.0 & 153.0 & \(3.7{\times}\) \\
  \(\Phi\), decoder GPU & Native decoding & 476.4 & 220.8 & \(2.2{\times}\) \\
  \(\Psi\), rendering test & 3DGS rasterization & 763--841 & 577.0 & \(1.3\)--\(1.5{\times}\) \\
  \midrule
  \multicolumn{2}{@{}l}{\textit{Interactive session operations (\(\mathrm{SP}{=}14\))}} &
  \multicolumn{3}{r@{}}{Time (ms)} \\
  \multicolumn{2}{@{}l}{Session ready, \(736{\times}1280\) (cold \(\to\) cached)} & \multicolumn{3}{r@{}}{\(3{,}465 \to 213.5\)} \\
  \multicolumn{2}{@{}l}{Session ready, \(1280{\times}704\) (cold \(\to\) cached)} & \multicolumn{3}{r@{}}{\(3{,}131 \to 191.0\)} \\
  \multicolumn{2}{@{}l}{Apply four references (baseline \(\to\) optimized)} & \multicolumn{3}{r@{}}{\(1{,}063 \to 562\)} \\
  \multicolumn{2}{@{}l}{Event suffix prefill (20--60 tokens)} & \multicolumn{3}{r@{}}{\(\approx 60\)} \\
  \bottomrule
\end{tabular*}
\end{table}

\paragraph{\textbf{Host contention and interactive updates.}}
Running \(\Phi\) concurrently with native \(\Psi\) on one host GPU slows \(\Phi\) by \(3.7{\times}\) (Table~\ref{tab:inf-interaction}), sharing a host GPU with native decoding slows \(\Phi\) by \(2.2{\times}\), and placing \(\Psi\) beside 3DGS rasterization~\citep{kerbl20233d} stretches source encoding to \(763\)--\(841\text{ ms}\) (above the \(708.3\text{ ms}\) budget), motivating the dedicated rasterizer GPU in Section~\ref{sec:inf-hybrid-render}.
Cached graphs shorten aspect-ratio session setup from over \(3\text{ s}\) to \({\approx}0.2\text{ s}\) at \(\mathrm{SP}{=}14\) (\({\approx}0.4\text{ s}\) at \(\mathrm{SP}{=}7\)), the optimized four-reference update reduces update time by \(47.1\%\), and a 20--60 token event suffix prefills in \({\approx}60\text{ ms}\).

\paragraph{\textbf{Memory and tail-wave attention.}}
At \(1344{\times}768\) with eight context chunks, the optimized stack allocates \(34.6\text{ GiB}\) per DiT worker at \(\mathrm{SP}{=}14\) (four heads) and \(45.7\text{ GiB}\) at \(\mathrm{SP}{=}7\) (eight heads) after releasing the \(24.2\text{ GiB}\) AdaLN projections.
In standalone H200 kernel benchmarks against unsplit FlashAttention-3 (\(\max|\Delta|\le 10^{-2}\)) on three-latent chunks, tail-wave splitting lowers target attention by \(28.6\%\) (\(469 \to 335\,\mu\text{s}\) at \(1120{\times}640\), \(\mathrm{SP}{=}7\)) and \(16.6\%\) (\(661 \to 551\,\mu\text{s}\) at \(1344{\times}768\), \(\mathrm{SP}{=}8\)).
\FloatBarrier
\endgroup

%% file: sections/2_related.tex
\section{Related Work}

\subsection{Audiovisual Foundation Models}

Recent video foundation models generate video and audio in one backbone. Seedance~1.5~pro~\cite{seedance15} uses two coupled audio and video branches, MiniMax-H3~\cite{H3} takes text, image, video and audio in a shared context with native stereo output, and Wan-Streamer~\cite{wanstreamer} models video as a persistent world plus a temporal event stream for full-duplex interaction. LynnReal-Omni~\cite{lynnrealomni} covers seven video tasks with a 32B transformer and provides a 27B Flash variant for latency; EchoWM~\cite{echowm} conditions on a 6-DoF camera trajectory and generates video, ambient sound, music and speech together. Conditions are supplied per call, and the caller decides how they combine. Our planner instead emits a Stateful Multimodal Reference Sequence that the renderer reads.

\subsection{Interactive Worlds and Generative Rendering}

Latent-dynamics world models roll a compact state forward~\cite{ha2018world,hafner2023mastering}. Interactive generative systems keep the state explicit instead, in a form a language model can write, and let a renderer produce the pixels. LynnReal-Omni~2.0~\cite{mao2026lynnreal} has an Omni-Agent for grounding, storyboarding and 3D authoring, Omni-Director as the text encoder, and Omni-Base/Omni-Flash as the renderer, reaching sub-second latency with a three-step LoRA. Vidu~S3~\cite{zhang2026vidu} covers avatar, editing and game cases on a mixture-of-experts backbone; in game mode an agent edits a game program while a streaming renderer draws the frames. CodeWM~2.0 (CWM~2.0)~\cite{wang2026code} shares one conditioning interface over structural proxies, an appearance reference and language between a bidirectional creation model and a causal four-step streaming model. StreamRender-H3~\cite{streamrenderh3_2026} gives the world state to a Three.js game engine and post-trains MiniMax-H3 into a two-step renderer. Reference conditioning such as IP-Adapter~\cite{ye2023ip} injects an image into a diffusion model through a small adapter. Our renderer pairs the reference sequence with hybrid 3D Gaussian Splatting--video rendering~\cite{kerbl20233d} for spatial scenes.

\subsection{Streaming Video Diffusion and Few-Step Distillation}

A block-causal attention mask lets a video diffusion model generate one chunk at a time.
CausVid~\cite{yin2025causvid} uses distribution matching distillation (DMD) to train a four-step causal student from a bidirectional teacher.
Self Forcing~\cite{huang2025selfforcing} and Self Gradient Forcing~\cite{zhuang2026self} train the student on its own rollouts, matching the history it sees at inference.
Rolling Forcing~\cite{rollingforcing} denoises a moving window of frames at different noise levels while retaining the first frames as attention sinks.
Causal Forcing~\cite{causalforcing} uses an autoregressive teacher to initialize the student before DMD, and Causal Forcing++~\cite{causalforcingpp} uses causal consistency distillation to generate each frame in one or two steps.
In CodeWM~2.0~\cite{wang2026code}, ProForcing distills the student first on recorded video histories and then on its own predictions, supporting 30-minute rollouts.

Progressive distillation~\cite{salimans2022progressive} and consistency distillation~\cite{song2023consistency} shorten the sampling trajectory.
DMD~\cite{yin2024improved} trains a few-step student to match the teacher's output distribution.
JoyAI-Video-Edit~\cite{xiao2026joyai} combines two-step Source-Anchored DMD with autoregressive distillation on long sequences, reaching about 30 frames per second at 720p on one GPU.
EchoWM~\cite{echowm} follows progressive training with autoregressive post-training.

DMD can score an intermediate prediction before the student finishes denoising.
Following LynnReal-Omni~\cite{lynnrealomni}, we sample the scoring time from the interval traversed by the step that produced the prediction.
As analyzed in Section~\ref{sec:ablation-scoring-interval}, this choice directly shapes the audio quality trade-offs relative to full-range sampling.

A fixed scoring window can span two actions governed by different instructions.
In our multi-event training clips, the student learns from windows that span the instruction change.
During distillation, the student keeps its own audiovisual history, but the teacher and critic score one sampled segment under its own instruction.
As demonstrated in Section~\ref{sec:ablation-interleaved}, providing both scorers with the pre-switch frame substantially improves instruction execution and visual continuity across turn boundaries.

%% file: sections/5_conclu.tex
\section{Conclusion}

We presented \modelname{}, an agent-driven real-time
streaming interactive world model.
We co-designed the Omni Planner and Omni Streaming Renderer around a Stateful Multimodal Reference Sequence that encodes the unified world state and gives the planner fine-grained structure control over the generative renderer.
The planner uses recent frames and interaction memory to interpret multimodal requests and plan actions and dialogue.
It updates only the affected instructions, visual references, and spatial controls, leaving other subject--reference bindings intact.
The causal Omni Streaming Renderer reads these updates at chunk boundaries and combines the active structural conditions with recent audiovisual history to stream 720p video and synchronized stereo audio, one chunk at a time.
We adapted the bidirectional audiovisual base model MiniMax-H3 to this control interface through joint training on seven tasks.
We then used chunk-wise causal teacher forcing for streaming generation and multi-event interleaving for midstream instruction changes.
Distillation on the renderer's own rollouts reduced steady-state sampling to four denoising steps per chunk.
We aligned scoring with instruction boundaries and conditioned the teacher and critic on the student's pre-switch frame.
Across 238 sessions, this reduced the seam break rate from 0.175 with fixed-window distillation to 0.006.
\modelname{} outperformed its base model on all shared benchmarks and surpassed specialist video editors and renderers on their respective tasks.
It approached the performance of leading closed-source commercial models and ranked first overall on both proxy rendering and reference-guided editing benchmarks.
Our disaggregated runtime overlaps encoding, denoising, and decoding across GPUs and updates references in place using a segmented KV cache.
In video-only tests on two H200 nodes, the median interval between 17-frame chunks was 442.3\,ms, within the 708.3\,ms playback budget.
For spatial interaction, we combine 3D Gaussian splatting with generated video and use rotational reprojection to follow head motion between chunks.

\paragraph{\textbf{Limitations and Future Work.}}
Despite these advances, several challenges remain in achieving fully immersive, real-time interaction.
Our current system applies control updates at chunk boundaries and has yet to support full-duplex interaction.
We aim to enable simultaneous perception and audiovisual generation, allowing users to interrupt, respond, and redirect the interaction in real time.
We also plan to jointly train the Omni Planner and Omni Streaming Renderer, enabling them to co-evolve through interaction and improve both multimodal planning and rendering fidelity.
Furthermore, we seek to reduce end-to-end generation latency, scale to higher native resolutions, and enhance spatial immersion through viewpoint-consistent visual generation and spatial audio that dynamically adapts to the user's position and orientation.

\section*{Acknowledgement}
We thank the MiniMax-H3 team for their model and research, which laid the base for our Omni Streaming Renderer.
We also gratefully acknowledge the Shanghai Innovation Institute (SII) for providing the computational resources that supported the training and inference of \modelname{}.

\newpage
\section*{Contributors}

\begingroup
\raggedright
\setlength{\parindent}{0pt}
\setlength{\parskip}{0pt}

\textbf{Core Contributors and Contributors are sorted alphabetically by first name, excluding advisors.}\par

\medskip
\textbf{Core Contributors:}\\
Dianyi~Wang$^{*}$, Leheyi~De, Shu~Yao, Wenhan~Wang, Wenhao~Fan,
Xiangzhao~Hao, Xiaotian~Yang, Zhiyue~Zhao, Zhongyao~Wang,
Zongbao~Zhang\par

\bigskip
\textbf{Contributors:}\\
Bo~Peng, Chaofan~Ma, Gengxiong~Zhuang, Ji~Zhao, Junshu~Pan, Qian~Yu, Xianghao~Yu, Xuehai~Bai, Yan~Hu, Yuanyang~Yin, Yuhan~Zhang,
Ziyang~Chu, Zongyang~Qiu\par

\bigskip
\textbf{Advisors:} Huipeng~Deng, Bin~Fu, Qiaosheng~Zhang,
Kaipeng~Zhang, Tong~Wu$^{*\dagger}$, Yu~Qiao$^{\dagger}$\par

\bigskip
\textbf{Affiliations:}\\
Shanghai Innovation Institute\\
Fudan University\\
Shanghai Jiao Tong University\\
Huazhong University of Science and Technology\\
East China Normal University\\
Zhejiang University\\
University of Electronic Science and Technology of China\\
Beihang University\\
University of Science and Technology of China\\
The Chinese University of Hong Kong\\
Westlake University\\
The University of Sydney\\
The Hong Kong University of Science and Technology (Guangzhou)\par

\bigskip
$^{*}$\,Project Leads \qquad
$^{\dagger}$\,Corresponding Authors\par

\endgroup

\newpage

%% file: sections/6_appendix.tex
\section{Agent-Driven Multimodal Conditioning}
\label{app:training-prompt}

For single-turn and offline tasks, \modelname{} uses a standalone conditioning planner. It translates a single multimodal request into the structured conditioning specification \(P_t\) of the shared control protocol \mbox{\(\mathcal{R}_t=(P_t,I_t,F_t,V_t,S_t)\)} (Section~\ref{sec:gwm-planner}). Five tasks share one audiovisual MLLM policy. The separate stateful Omni Planner uses the same protocol and manages interaction memory across turns.

\begin{table}[htbp]
\tablestyle{2pt}{1.12}
\caption{\textbf{Conditioning inputs and execution paths.} All tasks require a text instruction. }
\label{tab:rewriter-tasks}
\begin{tabular*}{\linewidth}{@{\extracolsep{\fill}}lllc@{}}
\toprule
Task & Visual inputs & Execution path & Sections in \(P_t\)\\
\midrule
Text-to-AV generation           & None & MLLM planning & 6\\
Image-and-text-to-AV generation & First frame \(F_t\) & MLLM planning & 6\\
Reference-guided generation     & 1--9 reference pictures \(I_t\) & MLLM planning & 6\\
Reference-guided editing        & Source video \(V_t\) and 1--9 pictures \(I_t\) & MLLM planning & 6\\
Proxy video rendering           & Control video \(S_t\) and optional first frame \(F_t\) & MLLM planning & 6\\
Live video editing              & Source video \(V_t\) & Local fast path & 3\\
\bottomrule
\end{tabular*}
\par\smallskip\parbox{\linewidth}{\centering\textbf{Full format}\quad\texttt{subject\_definitions}, \texttt{summary}, \texttt{retention\_analysis},\\ \texttt{detailed\_description}, \texttt{overall\_soundscape}, \texttt{non\_diegetic\_music}}
\end{table}

\paragraph{\textbf{Dual-path routing and multimodal grounding.}}
We validate a nonempty instruction, task-specific media counts (Table~\ref{tab:rewriter-tasks}), and regular files before execution. Live video editing takes a deterministic local fast path (subject definitions, edit instruction, summary) without frame decoding or API calls; we recommend English because the trimmed instruction is inserted verbatim. On the MLLM planning path, we select \mbox{\texttt{<Video 1>}} frames nearest to uniformly spaced timestamps, including both endpoints (default six, minimum two), omitting audio. Frames precede ordered \mbox{\texttt{<Picture k>}} inputs, with RGB JPEG long sides capped at 768~px for frames and 1,024~px for pictures. Dry runs perform the same input validation and grounding without invoking the MLLM or emitting \(P_t\).

\begin{figure}[htbp]
\centering
\begin{tcolorbox}[colback=onbg!2,colframe=onbg!27,boxrule=0.5pt,arc=2pt,boxsep=0pt,left=6pt,right=6pt,top=5pt,bottom=5pt,before skip=0pt,after skip=3pt]
\setlength{\parindent}{0pt}\setlength{\parskip}{0pt}
\begin{minipage}[c]{0.56\linewidth}
\centering
\includegraphics[width=\linewidth]{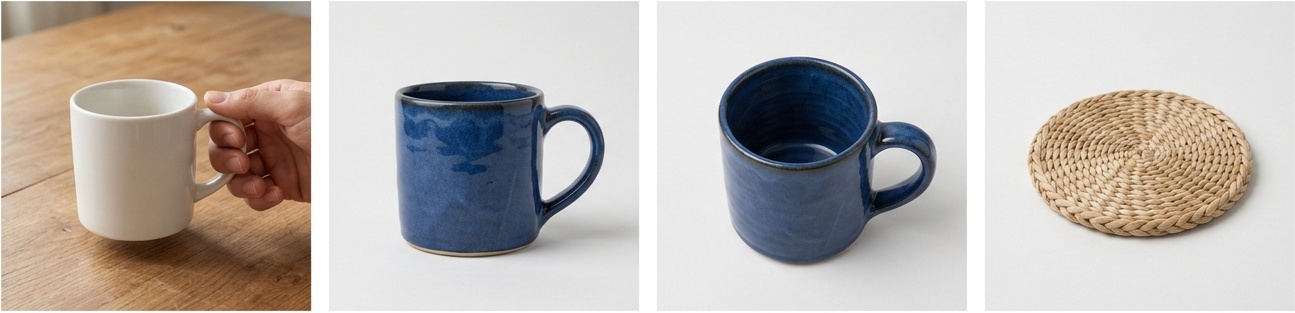}\par
\scriptsize\setlength{\tabcolsep}{0pt}
\begin{tabularx}{\linewidth}{@{}*{4}{>{\centering\arraybackslash}X}@{}}
(a)~\texttt{<Video 1>} & (b)~\texttt{<Picture 1>} & (c)~\texttt{<Picture 2>} & (d)~\texttt{<Picture 3>}\\
Source frame & \texttt{<Subject 1>} & \texttt{<Subject 1>} & \texttt{<Subject 2>}\\
\end{tabularx}
\end{minipage}\hfill
\begin{minipage}[c]{0.41\linewidth}
\footnotesize\RaggedRight
\textbf{Reference-guided editing}\par\smallskip
\textit{User instruction}\par
``Replace the white mug with the blue mug and place it on the woven coaster. Keep the hand motion, camera framing, and a soft muted thud.''\par
\end{minipage}\par
\vspace{4pt}{\color{onbg!30}\hrule height 0.5pt}\vspace{3pt}
\begingroup
\raggedright\ttfamily\footnotesize\frenchspacing
\microtypesetup{protrusion=false,expansion=false}
\hyphenpenalty=10000\exhyphenpenalty=10000
{\color{onbg}\bfseries subject\_definitions:}\par
\mbox{<Video 1>} is the source video to be edited.\par
\mbox{<Subject 1>} is the object shown in \mbox{<Picture 1>}, \mbox{<Picture 2>}.\par
\mbox{<Subject 2>} is the object shown in \mbox{<Picture 3>}.\par
\vspace{2pt}
{\color{onbg}\bfseries summary:}\par
[video editing + reference generation] The target video is an edited version of \mbox{<Video 1>}. A hand lowers a blue ceramic mug (\mbox{<Subject 1>}) onto a circular woven coaster (\mbox{<Subject 2>}) resting on a wooden table in a static close-up shot.\par
\vspace{2pt}
{\color{onbg}\bfseries retention\_analysis:}\par
\mbox{<Video 1>}: source\_edit - apply only the specified changes, preserving all unspecified regions, motion, timing, camera, and attributes.\par
\mbox{<Subject 1>}: replacement - replace white mug in \mbox{<Video 1>} with \mbox{<Subject 1>}, retaining its staging and motion.\par
\mbox{<Subject 2>}: identity\_reference - preserve the referenced appearance of \mbox{<Subject 2>} in the described action.\par
\vspace{2pt}
{\color{onbg}\bfseries detailed\_description:}\par
Realistic style, soft natural indoor lighting. \mbox{[Shot 1]} In a static close-up, a hand holding a blue ceramic mug (\mbox{<Subject 1>}) steadily lowers it onto a round woven coaster (\mbox{<Subject 2>}) on a wooden tabletop, resting it completely flat.\par
\vspace{2pt}
{\color{onbg}\bfseries overall\_soundscape:}\par
A soft muted thud sounds as the base of the mug settles onto the woven coaster.\par
\vspace{2pt}
{\color{onbg}\bfseries non\_diegetic\_music:}\par
N/A\par
\endgroup
\end{tcolorbox}
\caption{\textbf{Reference-guided editing via the standalone conditioning planner.} The 2~s source clip repeats still image~(a) at 24~fps, with motion and impact sound specified in the user instruction. The resulting six-section conditioning specification \(P_t\) is reproduced verbatim.}
\label{fig:appendix-multiref-edit}
\end{figure}

\paragraph{\textbf{Entity-centric audiovisual planning.}}
The planner emits a task-specific JSON plan (with fields such as \texttt{continuation} and \texttt{subjects}) that is assembled into \(P_t\). For image-and-text generation, opening-frame \texttt{observations} are structurally validated during planning and omitted from \(P_t\). The MLLM groups views by entity and role under one \mbox{\texttt{<Subject j>}} (character, animal, object, environment, or graphic asset). Each binding specifies \texttt{identity\_reference}, \texttt{attribute\_transfer}, or, for edits only, \texttt{replacement} with a non-null \texttt{source\_target} (Figure~\ref{fig:appendix-multiref-edit}). The policy requires English prose while preserving verbatim on-screen text, dialogue, and lyrics in their original language, separates scene sounds from the score, and assigns \texttt{N/A} to each absent layer.

\paragraph{\textbf{Closed-loop verification and repair.}}
A deterministic verifier assembles media and subject definitions, retention clauses, task prefixes, and headers into \(P_t\). Structural checks cover exact JSON keys, section order, contiguous labels, full picture coverage, subject tags in both captions, canonical formatting of recognized absence markers, and 20--800 words in the assembled \texttt{detailed\_description}. When verification fails and attempts remain, the planner receives diagnostic feedback and revises its plan against the original request.

\section{Evaluation Protocol}
\label{app:eval-protocol}
\subsection{Benchmark inputs and inference parameters}

Table~\ref{tab:eval-settings} defines the evaluation unit for each benchmark. We pair runs by example identifier and, where supported, by seed. Each WorldDraft scene contributes nine conditions with the same target description and seed. Each Physics-IQ experiment contributes three camera views, each paired with the corresponding switch frame and take-1 description. 

\begin{table}[htbp]
\tablestyle{2pt}{1.12}
\caption{Evaluation tasks and media inputs accompanying the text instruction. SolarRenderer denotes the generalization split. Counts precede seed replication. Lengths are given at 24~fps.}
\label{tab:eval-settings}
\begin{tabular*}{\linewidth}{@{\extracolsep{\fill}}llrrrr@{}}
\toprule
Benchmark & Task & Media inputs & Examples & Seeds & Frames\\
\midrule
OpenVE-Bench~\citep{eval_openve} & Live video editing & Source video & 308 & 1 & 31--129\\
RefVIE-Bench~\citep{eval_kiwi} & Reference-guided editing & Source video, reference image & 120 & 1 & 55--158\\
WorldDraft~\citep{eval_worlddraft} & Proxy video rendering & Control video & $48\times9$ & 1 & 120\\
SolarRenderer~\citep{fang2026solarrenderer} & Proxy video rendering & Control video, first frame & 208 & 1 & 158\\
Physics-IQ Verified~\citep{eval_physiq} & \multicolumn{2}{l}{Image-and-text-to-AV generation\hskip 0pt plus 1filll\relax Switch frame} & $66\times3$ & 4 & 120\\
StreamAV-Bench (Interactive)~\citep{eval_streamav} & Text-to-AV generation & None & 160 & 1 & 4{,}320\\
\bottomrule
\end{tabular*}
\par\smallskip\parbox{\linewidth}{\small We use seed 42 for single runs on the first four benchmarks and seeds 42, 2027, 7291, and 41201 for Physics-IQ. For APIs without seed control, each replicate is a separate request. Table~\ref{tab:baseline-exports} and the accompanying text detail input restrictions. For WorldDraft, we report official leaderboard scores whenever available, and ultilize LynnReal-Omni 2.0 Base as baseline.}
\end{table}
\noindent\textbf{Unless otherwise specified, we use the default sampling parameters from the official inference code for each open-source baseline.}

\begin{table}[t]
\tablestyle{2pt}{1.12}
\caption{Inference configurations. We report representative native resolutions for landscape inputs. Actual dimensions may vary with aspect ratios and model-specific constraints. A dash denotes an unspecified or inapplicable setting.}
\label{tab:baseline-sampling}
\begin{tabular*}{\linewidth}{@{\extracolsep{\fill}}llrcc l@{}}
\toprule
Model & Native resolution & fps & Steps & Video shift & Guidance\\
\midrule
Wan 3.0~\citep{eval_wan} & $1280\times720$ & 30 & API & API & API\\
Seedance 2.5 Standard~\citep{eval_seedance} & $1280\times720$ & 24 & API & API & API\\
MiniMax-H3 Ref2VA~\citep{H3} & $1344\times768$ & 24 & 50 & 12 & 1.0\\
Pika-H3 Flex Turbo~\citep{eval_pika} & $1344\times768$ & 24 & 4 & 12 & 1.0\\
LynnReal-Omni 2.0 Flash~\citep{mao2026lynnreal} & $1344\times768$ & 24 & 3 & 12 & 1.0\\
OmniWeaving-8.3B~\citep{omniweaving2026} & $848\times480$ & 24 & 50 & 7 & 6\\
\midrule
JoyAI-Video-Edit-16B~\citep{xiao2026joyai} & $1272\times720$ & 16 & 2 & 5.159 & --\\
Vidu S3 Editing Pro~\citep{zhang2026vidu} & $1344\times768$ & 24 & 2 & Grid & --\\
Bernini-R-14B~\citep{eval_bernini} & $848\times480$ & 16 & 40 & 5 & Task-specific\\
Wan2.1-VACE-14B~\citep{jiang2025vace} & $1280\times720$ & 16 & 50 & 16 & 5\\
\midrule
SolarRenderer Causal~\citep{fang2026solarrenderer} & $1344\times768$ & 24 & 4/chunk & 12 & --\\
StreamRender-H3~\citep{streamrenderh3_2026} & $1344\times768$ & 24 & 2/chunk & 6 & --\\
CWM~2.0~\citep{wang2026code} & $1344\times768$ & 24 & 4/chunk & 12 & 1.0\\
\midrule
TaoMate-HD-preview~\citep{eval_taomate_hd} & $1376\times768$ & 24 & -- & -- & --\\
TaoMate-H3 (3-Step LoRA)~\citep{eval_taomate_h3} & $1376\times768$ & 24 & 3 & -- & --\\
\midrule
\modelname{} & $1344\times768$ & 24 & $8\to4$ & 12 & --\\
\bottomrule
\end{tabular*}
\end{table}

\paragraph{\textbf{Autoregressive sampling.}}
\modelname{} uses eight steps for the first chunk and four thereafter, with sliding-local rotary embeddings over eight chunks, audio shift 3, final step scale 0.5, and unit adapter strength. Each update uses only the conditional prediction. For $N$ target frames, the chunk count and requested frame count are
\[
 k=\lceil N/17\rceil, \qquad A(N)=5+17k .
\]
We retain the first $N$ of $17k$ decoded frames. For five seconds, we request 141 frames, decode 136, and~retain~120.

\subsection{Model-specific conditioning and temporal sampling}

\begin{table}[t]
\tablestyle{2pt}{1.12}
\caption{Generation lengths by model and benchmark. Entries give requested frame counts at the rates in Table~\ref{tab:baseline-sampling}, explicit durations, or input-dependent rules. A dash indicates a task outside the comparison scope. Solar denotes the generalization split.}
\label{tab:baseline-exports}
\begin{tabular*}{\linewidth}{@{\extracolsep{\fill}}lccccc@{}}
\toprule
Model & OpenVE & RefVIE & WorldDraft & Solar & Physics-IQ\\
\midrule
Wan 3.0~\citep{eval_wan} & Auto & Auto & Auto & Auto & 5 s\\
Seedance 2.5~\citep{eval_seedance} & Auto & Auto & 5 s & $158/24$ s target & 5 s\\
MiniMax-H3~\citep{H3} & $H(\max(N,96))$ & $H(\max(N,96))$ & 124 & 158 & 124\\
Pika-H3~\citep{eval_pika} & $H(N)$ & $H(N)$ & 124 & 158 & 124\\
LynnReal-Omni 2.0 Flash~\citep{mao2026lynnreal} & $N$ & $N$ & 120 & 158 & 120\\
OmniWeaving-8.3B~\citep{omniweaving2026} & $U_8(N)$ & $U_8(N)$ & 121 & 161 & 121\\
\midrule
JoyAI-Video-Edit-16B~\citep{xiao2026joyai} & $U_8(M)$ & $U_8(M)$ & --- & --- & ---\\
Vidu S3 Editing Pro~\citep{zhang2026vidu} & $U_4(N)$ & $U_4(N)$ & --- & --- & ---\\
Bernini-R-14B~\citep{eval_bernini} & $4\lceil N/6\rceil+1$ & $4\lceil N/6\rceil+1$ & --- & --- & ---\\
Wan2.1-VACE-14B~\citep{jiang2025vace} & $U_4(M)$ & $U_4(M)$ & --- & --- & ---\\
\midrule
SolarRenderer Causal~\citep{fang2026solarrenderer} & --- & --- & 158 & 158 & ---\\
StreamRender-H3~\citep{streamrenderh3_2026} & --- & --- & Stream & Stream & ---\\
CWM~2.0~\citep{wang2026code} & --- & --- & 124 & 158 & ---\\
\midrule
\modelname{} & $A(N)$ & $A(N)$ & 141 & 175 & 141\\
\bottomrule
\end{tabular*}
\par\smallskip\parbox{\linewidth}{\small For duration $T$ in seconds, $N=\lceil24T\rceil$ and $M=\lceil16T\rceil$. We write $U_d(n)=1+d\lceil(n-1)/d\rceil$, $H(n)=5+17\lceil(n-5)/17\rceil$, and $A(n)=5+17\lceil n/17\rceil$. Auto requests the input duration. Stream processes chunks until the target interval is covered. On StreamAV-Bench, \modelname{}, TaoMate-HD-preview~\citep{eval_taomate_hd}, and TaoMate-H3 (3-Step LoRA)~\citep{eval_taomate_h3} each generate one continuous 180~s stream per example.}
\end{table}

\paragraph{\textbf{Prompt adaptation.}}
We use Gemini~3.8 Flash~\cite{google_gemini38_flash_2026} for agent-driven prompt adaptation in MiniMax-H3, Pika-H3, Bernini-R, SolarRenderer, StreamRender-H3 and our model. For SolarRenderer, we rewrite only prompts that fail its format check. For StreamRender-H3, we condition each rewrite on three published examples.

\paragraph{\textbf{Input adaptation.}}
For Seedance edits shorter than four seconds, we repeat the final input frame and score only the original interval. On WorldDraft, StreamRender-H3 receives no separate reference image. For CWM~2.0, we use the first proxy frame as the reference and omit the target text.

\subsection{Video alignment and scoring}
\begingroup\normalsize

\paragraph{\textbf{Spatial and temporal alignment.}}
For the five editing, proxy rendering, and physics benchmarks, we retain native outputs and construct a separate evaluation copy for each example. After correcting orientation and pixel aspect ratio, we scale a frame of size $w\times h$ by the factor
\[
 s=\max\!\left(\frac{W}{w},\frac{H}{h}\right).
\]
We resize with Lanczos resampling and center-crop to $W\times H$. We use $1344\times768$ for landscape and $768\times1344$ for portrait. On WorldDraft, we propagate the known proxy-to-output transformation to the annotated coordinates and preserve native frame-rate metadata for quality evaluation.

We sample edits at $t_i=i/24<T$ using the nearest presentation timestamps in both clips. For WorldDraft, we evaluate the first five seconds of each output against the corresponding interval of the 16~fps draft. We trim excess footage and exclude incomplete intervals until regenerated. Padding applies only to conditioning inputs. We do not fit a temporal offset to the output.

On StreamAV-Bench~\citep{eval_streamav}, each 180~s stream (4{,}320 frames at 24~fps and 48~kHz audio) is evaluated directly at its native landscape resolution without prior resizing or cropping ($1344\times768$ for \modelname{} and $1376\times768$ for TaoMate-HD-preview and TaoMate-H3 (3-Step LoRA)). Across all six benchmarks, evaluators may resize or subsample inputs internally.

\paragraph{\textbf{OpenVE-Bench.}}
We apply the Kiwi-Edit templates~\cite{eval_kiwi,eval_kiwi_code} to the 308 selected edits from OpenVE-Bench~\cite{eval_openve}. Our judge, Gemini~3.8 Flash~\cite{google_gemini38_flash_2026}, receives the original instruction and two separate clips in source--output order. We average three category-specific ratings on a 1--5 scale for each edit. Overall is the unweighted mean of the five category means for global style transfer, background change, local modification, local removal, and local addition.

\paragraph{\textbf{RefVIE-Bench.}}
We use Gemini~3 Flash (\texttt{gemini-3-flash-preview})~\cite{google_gemini3_flash_preview_2025} to evaluate RefVIE-Bench~\cite{eval_kiwi}. The judge receives the reference image, followed by the source and edited clips~\cite{eval_kiwi_code}. For subject edits it rates identity, temporal fidelity, and physical integration. For background edits it rates reference adherence, matting, and visual harmony. We average the three 1--5 scores per edit and report subject ($S$, 80 edits) and background ($B$, 40 edits) means. The pooled score is
\[
 \mathrm{Pooled} = \frac{80S + 40B}{120}.
\]

\paragraph{\textbf{WorldDraft.}}
We follow the released evaluation pipeline~\cite{eval_wd_metrics}. Qwen3.6-27B~\cite{eval_qwen36judge} answers attribute and event questions. ViPE~\cite{eval_vipe} estimates camera motion. SAM~3~\cite{eval_sam3} tracks objects, with SAM~2.1 Hiera-Large~\cite{eval_sam21} initialized from a ground-truth box if a category goes undetected throughout the clip. Visual quality averages MUSIQ and LAION aesthetic scores~\cite{eval_musiq,eval_laion_aes}. Across common valid scene families, we compute world preservation (WP), target realization (RF), appearance persistence (AP), and visual quality (VQ) for each of the nine conditions $c$. On a 100-point scale,
\[
 R=\frac{1}{9}\sum_c \mathrm{WP}_c^{0.40}\mathrm{RF}_c^{0.20}\mathrm{AP}_c^{0.30}\mathrm{VQ}_c^{0.10},
 \qquad \mathrm{Overall}=0.50R+0.25G+0.25C .
\]
Granularity gain $G$ equals 50 plus one sixth of the summed changes in WP, RF, and AP from P0 to P2 under neutral appearance. Conflict robustness $C$ combines RF and AP under conflicting appearance with penalties for lost realization and color leakage at P1~\cite[Appendix B.4]{eval_worlddraft}.

\paragraph{\textbf{SolarRenderer.}}
On the 208 generalization examples, Gemini~3.8 Flash at temperature zero compares each output with the released anchor in both orders~\cite{fang2026solarrenderer,eval_solar_code}. A win and a tie count as a win. Opposing preferences or two ties yield a tie. We pool these comparisons with published matches on the same split and fit independent Bradley--Terry models~\cite{eval_bradley_terry} for overall preference, visual quality, structure and motion, and first-frame consistency. Each Elo scale has mean 1,000 and 400 points per tenfold change in odds~\cite{eval_elo}. We report Overall Elo from the preference question.

\begingroup
\interlinepenalty=10000
\paragraph{\textbf{SolarRenderer automatic score.}}
We normalize metrics using the released ranges and equally weight four groups on a 0--100 scale~\cite{eval_solar_code}. Quality combines DOVER, LAION aesthetics, and VideoScore2~\cite{eval_dover,eval_laion_aes,eval_vs2}. Stability combines low-frequency flicker and adjacent-frame DINOv2 similarity~\cite{eval_dino}. Structure combines CoTracker3 motion error~\cite{eval_track} and edge F1. First-frame consistency measures DINOv2 similarity between the last second and the initial image.
\par\endgroup

\paragraph{\textbf{Physics-IQ Verified.}}
Across three views of 66 experiments, we generate five-second videos under four seeds (42, 2027, 7291, 41201). The official \href{https://github.com/google-deepmind/physics-IQ-benchmark}{Verified evaluator}~\cite{eval_physiq} computes three overlap metrics (spatial, spatiotemporal, and weighted spatial) from motion masks and mean squared error from RGB frames. It normalizes these metrics against variation across real takes. We report the mean and sample standard deviation across the four runs on a 100-point scale.

\begingroup
\interlinepenalty=10000
\paragraph{\textbf{StreamAV-Bench.}}
We evaluate 160 continuous three-minute streams from the Interactive track~\citep{eval_streamav}, spanning eight visual and five audio domains.
Of the 800 mid-stream updates, 360 are video-only, 280 are joint audio--video, and 160 are audio-only.
Updates fall into four categories (Agent Action, Entity State Change, Audio Change, and Environment Change) and have Independent, Adjacent, or Long-Range dependencies.
We score all three models using automated objective metrics and Qwen3-Omni-30B-A3B-Thinking~\citep{xu2025qwen3omni} as the MLLM judge.
Table~\ref{tab:appendix-streamav-full} gives metric definitions, evaluator types, and scores for all 11 interactive dimensions.
We omit native chunk boundary continuity (NBC), runtime throughput (FPS), and time to first chunk (TTFC). Section~\ref{sec:exp-inference} benchmarks the serving efficiency of \modelname{} separately.
\par\endgroup

\begin{table}[htbp]
\tablestyle{3.5pt}{1.12}
\caption{StreamAV-Bench~\citep{eval_streamav} Interactive track metric specifications and results across all 11 scored dimensions. Scores here and in Table~\ref{tab:gwm-streamav} are rounded to three decimal places, and \textbf{bold} marks the best score in each row according to the indicated direction.}
\label{tab:appendix-streamav-full}
\begin{tabularx}{\linewidth}{@{}l>{\raggedright\arraybackslash}Xlcccc@{}}
\toprule
ID & Metric & Evaluator & Dir. & \makecell{TaoMate-HD-\\preview~\citep{eval_taomate_hd}} & \makecell{TaoMate-H3~\citep{eval_taomate_h3}\\(3-Step LoRA)} & \makecell{\modelname{}\\\textbf{(ours)}}\\
\midrule
VUF & Visual update following & MLLM Judge & $\uparrow$ & 2.112 & 2.060 & \textbf{3.791} \\
AUF & Audio update following & MLLM Judge & $\uparrow$ & 2.564 & 3.322 & \textbf{3.701} \\
PVUAR & Visual update achievement rate & MLLM Judge & $\uparrow$ & 0.284 & 0.273 & \textbf{0.714} \\
PAUAR & Audio update achievement rate & MLLM Judge & $\uparrow$ & 0.396 & 0.590 & \textbf{0.689} \\
PVRL & Visual response latency (s) & MLLM Judge & $\downarrow$ & 5.038 & 7.678 & \textbf{4.238} \\
PARL & Audio response latency (s) & MLLM Judge & $\downarrow$ & 3.890 & 4.759 & \textbf{2.350} \\
VSR & Visual state retention & MLLM Judge & $\uparrow$ & 4.646 & 4.382 & \textbf{4.664} \\
ASR & Audio state retention & MLLM Judge & $\uparrow$ & \textbf{4.296} & 2.933 & 3.904 \\
HDF & Adherence to historical dependencies & MLLM Judge & $\uparrow$ & 4.383 & 4.306 & \textbf{4.577} \\
PVC & Visual continuity at update boundaries & Hybrid & $\uparrow$ & 4.345 & \textbf{4.950} & 4.701 \\
PAC & Audio continuity at update boundaries & MLLM Judge & $\uparrow$ & \textbf{4.720} & 4.536 & 4.659 \\
\bottomrule
\end{tabularx}
\par\smallskip\parbox{\linewidth}{\small Hybrid combines the MLLM judge with automated objective metrics. PVRL and PARL measure response latency only for updates that achieve the requested visual or audio change, respectively.}
\end{table}
\par\endgroup